\pdfoutput=1
\documentclass[letterpaper,twocolumn,10pt]{article}
\usepackage{usenix2019_v3}

\usepackage{amsmath}
\usepackage{amssymb}
\usepackage{amsthm}
\usepackage{graphicx}
\usepackage{booktabs}
\usepackage{xspace}
\usepackage{enumitem}
\usepackage{pifont}
\usepackage{algorithm}
\usepackage[noend]{algpseudocode}
\usepackage{listings}
\usepackage[capitalise,noabbrev]{cleveref}
\crefname{algorithm}{Algorithm}{Algorithms}
\newtheorem{proposition}{Proposition}
\crefname{proposition}{Proposition}{Propositions}
\crefname{lstlisting}{Listing}{Listings}
\crefname{appendix}{Appendix}{Appendices}

\definecolor{codegreen}{rgb}{0,0.6,0}
\definecolor{codegray}{rgb}{0.5,0.5,0.5}
\definecolor{codepurple}{rgb}{0.58,0,0.82}
\definecolor{codered}{HTML}{C0392B}
\newcommand{\name}{Blink\xspace}
\newcommand{\fullslam}{full SLAM\xspace}
\newcommand{\indexing}{Motion Indexing\xspace}
\newcommand{\anchoring}{Motion-Adaptive Anchoring\xspace}
\newcommand{\tracking}{Cross-Anchor Tracking\xspace}
\newcommand{\egonet}{Ego-Motion Network\xspace}
\newcommand{\circled}[1]{\ding{\numexpr181+#1\relax}}

\newenvironment{denseitemize}{
  \begin{itemize}[topsep=2pt, partopsep=0pt, leftmargin=1.5em]
    \setlength{\itemsep}{2pt}
    \setlength{\parskip}{0pt}
    \setlength{\parsep}{0pt}
  }{\end{itemize}}

\usepackage{titling}
\usepackage[small, compact]{titlesec}
\usepackage[textfont={it}, font={small,bf}]{caption}
\begin{document}

\date{}

\title{\Large \bf \name: Efficient Egocentric Video Labeling for Robot Foundation Models}

\author{{\rm Runyu Lu$^{1}$ \quad Shenggui Li$^{2}$ \quad Ang Chen$^{1}$ \quad Mosharaf Chowdhury$^{1}$}\\[4pt]
{\rm $^{1}$University of Michigan \quad $^{2}$Nanyang Technological University}}

\maketitle

\begin{abstract}
Robot foundation models are increasingly trained on egocentric video, recorded by people who wear head-mounted cameras while performing everyday tasks.
The largest corpora already exceed a million hours.
Before such video can be used for training, every frame must be labeled with the poses of the wearer's head and hands.
Existing labeling pipelines obtain the head pose by running visual Simultaneous Localization and Mapping (SLAM) on every frame, which accounts for 74\%--85\% of their end-to-end time and makes their GPU cost grow linearly with the size of the corpus.
We observe that SLAM is designed for arbitrary video, whereas egocentric manipulation video is much narrower: the head moves slowly and unevenly, and the video codec has already captured its motion as motion vectors.

In this paper, we present \name, an egocentric video labeling system that exploits these properties to spend GPU time precisely where it is needed.
\name tracks head motion on the CPU using motion vectors and pixel tracking, and runs SLAM only on sparse anchor frames that are chosen before any GPU work and placed more densely where the head moves fast.
It is a drop-in replacement for existing pipelines, with a single parameter that trades GPU cost for accuracy.
We evaluate \name on more than 370{,}000 clips from five public datasets.
It reduces GPU hours by 7.9--11.8$\times$ compared to SLAM at the same accuracy, making end-to-end labeling 2.6--4.1$\times$ faster.
We also train robot models on its labels and show that they are as accurate as models trained on SLAM labels.
\end{abstract}

\section{Introduction}
\label{sec:intro}

\suppressfloats[t]
\begin{figure}[t]
  \centering
  \includegraphics[width=\columnwidth]{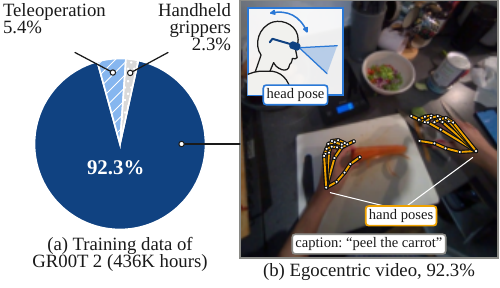}
  \caption{(a) Training data of GR00T~2~\cite{nvidia2026gr00t2}, a robot foundation model, by source: egocentric video is the largest share.
    (b) A frame of egocentric video with its labels: the head pose, the hand poses and a caption.}
  \label{fig:datasources}
\end{figure}

Robotics is emerging as the next major domain of foundation models~\cite{anthropic2026fable52,yang2026astranomy}.
A robot foundation model is trained on \emph{demonstrations}: videos in which every frame is paired with the action taken at that moment.
As with language models~\cite{kaplan2020scaling,hoffmann2022chinchilla}, more demonstrations in the training dataset lead to better models~\cite{black2024pi0,pi2025pi05,nvidia2025gr00tn1,nvidia2026gr00t2,zheng2026egoscale,dyna2026dyna2}.
To date, however, no corpus of robot demonstrations approaches the scale of the text and image corpora used to train language and vision models, because demonstrations are slow and expensive to collect.
Until recently, a common data source has been teleoperation, which requires a trained operator to work with an actual robot.
This is very costly: for instance, DROID~\cite{khazatsky2024droid}, a widely used teleoperated dataset, took 50 operators 12 months to reach 350 hours.
Recent approaches attempt to remove the need for a robot, e.g., by using handheld grippers such as the Universal Manipulation Interface (UMI)~\cite{chi2024umi,shafiullah2023dobbe,ha2024umionlegs,zhaxizhuoma2025fastumi}.
Even so, data collection still requires purpose-built hardware and dedicated collection sessions.

\textit{Egocentric} demonstrations have quickly become a major data source.
For example, they make up 92\% of the training data of GR00T~2~\cite{nvidia2026gr00t2} (\cref{fig:datasources}a).
To collect them, a person simply wears a commodity head-mounted camera (e.g., smart glasses, headsets) while performing everyday tasks without special tools (e.g., grippers)~\cite{grauman2022ego4d,grauman2024egoexo4d,hoque2025egodex,banerjee2025hot3d,perrett2025hdepic,punamiya2026egoverse}.
As a result, such video can be collected at internet scale, and is increasingly regarded as the most scalable source of robot training data~\cite{kareer2024egomimic,qiu2025humanoidpolicy,zheng2026egoscale}.
Recent robot foundation models are pre-trained on 20K~\cite{zheng2026egoscale}, 400K~\cite{nvidia2026gr00t2} and more than 1M hours~\cite{dyna2026dyna2} of such data.

At this scale, the bottleneck shifts from data collection to \textit{data labeling}.
Teleoperation records the robot's action command at every step.
In contrast, egocentric video captures only observations, so the action labels must be recovered by estimating the wearer's head (camera) pose~\cite{huang2025vipe} and hand poses~\cite{li2025vitra} in every frame (\cref{fig:datasources}b).
Current pipelines estimate these poses on the GPU, and the cost grows linearly with the size of the corpus.
We found that labeling takes 18$\times$ more GPU time than preparing the same video for video generation models~\cite{nvidia2026cosmoscurator} (\S\ref{sec:bg:pipeline}).
At this rate, labeling a million-hour corpus costs \$8--11 million~\cite{aws2026capacityblocks,google2026dwspricing}.
A more efficient labeling pipeline translates directly into more training data for the same budget.

\begin{figure}[t]
  \centering
  \includegraphics[width=\columnwidth]{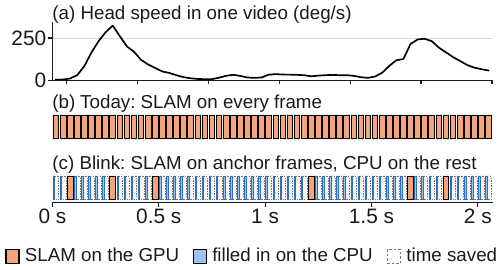}
  \caption{Labeling two seconds of one video.
    (a) The head speed.
    (b) Existing pipelines run SLAM on every frame.
    (c) \name runs SLAM only on anchor frames, which it places more densely where the head moves fast, and computes the poses of all other frames on the CPU.
    Each box is one frame; box widths are schematic.}
  \label{fig:concept}
\end{figure}

Head-pose estimation dominates this cost, accounting for 74--85\% of the labeling time (\S\ref{sec:bg:pipeline}).
Existing pipelines~\cite{nvidia2026gr00t2,zheng2026egoscale,li2025vitra,huang2025vipe} estimate the head pose with visual Simultaneous Localization and Mapping (SLAM)~\cite{campos2021orbslam3,teed2021droidslam,murai2025mast3rslam,li2025megasam}, which matches image points across frames to reconstruct the 3D scene along with the position and orientation of the camera in every frame.
A monocular depth network then recovers metric scale~\cite{hu2024metric3dv2,wang2025moge2,yang2024depthanythingv2,piccinelli2024unidepth}.
The learned SLAM systems that these pipelines use run a neural network on every frame, on the GPU.
We observe that egocentric manipulation video has two properties that SLAM ignores.
First, \emph{the head moves slowly and unevenly}: a person who manipulates objects keeps the workspace in view and looks away from it only briefly (\S\ref{sec:bg:opportunity}).
Accurate poses for a few frames are therefore enough to constrain the poses of the rest.
Second, \emph{the video file already contains a rough estimate of image motion}: the \emph{motion vectors} that video codecs such as H.264, H.265 and AV1~\cite{wiegand2003h264,sullivan2012hevc,han2021av1} compute to compress the video.
From them, the head rotation in every frame can be computed on the CPU.

We present \name, the first egocentric video labeling system that exploits these two properties to avoid most of the GPU work.
It runs SLAM on only a few frames, and it chooses more of them where the head moves fast.
It estimates the poses of all other frames on the CPU, from motion vectors and classical pixel tracking (\cref{fig:concept}).
\name does this with three techniques.
\emph{\indexing} reads the motion vectors of the whole video on the CPU and computes the head rotation in every frame, before any GPU computation (\S\ref{sec:design:mv}).
Motion vectors give neither the position of the head nor the scale of its motion.
\emph{\anchoring} therefore runs SLAM on a sparse set of \emph{anchor frames}, which it chooses from these rotations (\S\ref{sec:design:anchor}).
Finally, \emph{\tracking} computes the poses of the frames between the anchor frames on the CPU with classical pixel tracking~\cite{lucas1981iterative,kroeger2016dis}, to compensate for missing information between the anchor frames (\S\ref{sec:design:track}).

We evaluate \name on 378{,}732 video clips from five public egocentric datasets.
With SLAM on 5\% of the frames, \name matches the accuracy of SLAM (\S\ref{sec:eval:acc}) while using 7.9--11.8$\times$ fewer GPU hours for head-pose labeling (\S\ref{sec:eval:perf}).
This makes the whole labeling pipeline 2.6--4.1$\times$ faster.
In contrast, running SLAM on the same share of evenly spaced frames and interpolating in between is much less accurate (\S\ref{sec:eval:acc}).
Robot models trained on its labels are as accurate as those trained on SLAM labels (\S\ref{sec:eval:train}).

In summary, this paper makes the following contributions:
\begin{denseitemize}
  \item We show that SLAM-based head-pose estimation dominates the cost of labeling egocentric demonstrations and identify two properties of this workload that SLAM ignores: slow, uneven head motion and motion vectors already stored in the video file.
  \item We design and implement \name, which combines \indexing, \anchoring and \tracking to run SLAM only on sparse anchor frames and compute all other head poses on the CPU.
  \item We show on more than 370{,}000 clips from five representative public egocentric datasets that \name matches the accuracy of SLAM with far fewer GPU hours, and that robot models trained on its labels are as accurate as models trained on SLAM labels.
\end{denseitemize}

\section{Background and Motivation}
\label{sec:background}

\subsection{Robot Learning from Egocentric Video}
\label{sec:bg:data}

A robot foundation model is trained on demonstrations of the tasks that it should perform, and its capability grows with the amount of this data~\cite{dyna2026dyna2,zheng2026egoscale}.
Each training sample consists of camera images, a language instruction, and an \emph{action}, the motion that the robot executes over the following time steps.
Such demonstrations come from three sources: teleoperation of a robot~\cite{khazatsky2024droid}, handheld grippers that the operator carries in place of the robot~\cite{chi2024umi,zhaxizhuoma2025fastumi}, and egocentric video of a person who performs the task with their own hands~\cite{grauman2024egoexo4d,perrett2025hdepic}.

\begin{figure*}[t]
  \begin{minipage}[t]{\columnwidth}
    \vspace{0pt}
  \centering
  \includegraphics[width=\columnwidth]{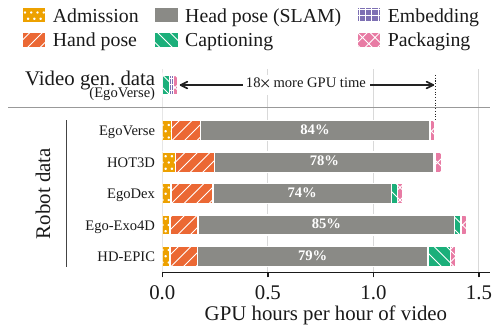}
  \caption{GPU time of preprocessing one hour of egocentric video on one NVIDIA H200.
    For robot training data, head-pose estimation with SLAM takes 74\%--85\% of the time.
    Preparing the same video for video generation models with Cosmos Curator~\cite{nvidia2026cosmoscurator} takes 18$\times$ less GPU time.}
  \label{fig:share}
  \end{minipage}\hfill
  \begin{minipage}[t]{\columnwidth}
    \vspace{0pt}
  \centering
  \includegraphics[width=\columnwidth]{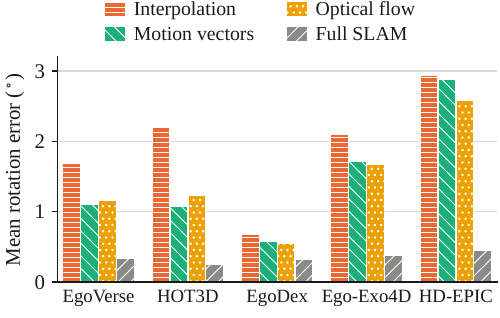}
  \caption{Rotation error of the frames inside a span of 20 frames on the development clips.
    Interpolation uses the SLAM poses at the two ends of the span; motion vectors and optical flow use no SLAM pose.
    Motion vectors match optical flow and are at least as accurate as interpolation, but they do not reach \fullslam.}
\label{fig:motivation}
  \end{minipage}
\end{figure*}

Egocentric video has become the largest source of this data, and its amount is growing: GR00T~2~\cite{nvidia2026gr00t2} is trained on about 400K hours of it, 92\% of its training data (Figure~\ref{fig:datasources}a), and Dyna-2~\cite{dyna2026dyna2} on more than 1M hours.
However, egocentric video provides no action labels: the motion of the wearer's head and hands must be recovered from the video itself.

To train a robot foundation model from egocentric video, every frame must be annotated with (a) the pose of the camera, which is worn on the head~\cite{huang2025vipe}, (b) the poses of both hands~\cite{li2025vitra}, and (c) a language description of the task~\cite{leng2026flora}.
A labeling pipeline therefore consists of several stages: an admission check that rejects unusable video, hand-pose estimation~\cite{pavlakos2024hamer,dong2024hamba,potamias2025wilor,zhang2025hawor}, head-pose estimation, captioning~\cite{leng2026flora}, and packaging into the training format.

Existing pipelines estimate the head pose with SLAM~\cite{nvidia2026gr00t2,zheng2026egoscale,li2025vitra,huang2025vipe,kareer2025emergence,wu2026lingbotvla2,jeong2026huro,li2026egolive,deng2026humannet}.
SLAM builds a 3D map of the scene and localizes every frame against this map.
This requires matching scene points across frames, for which learned SLAM systems run a neural network on the GPU for every frame~\cite{teed2021droidslam,murai2025mast3rslam,li2025megasam}.

\subsection{The Cost of Labeling Egocentric Video}
\label{sec:bg:pipeline}

Running SLAM on every frame yields accurate head poses, but its cost dominates labeling and grows linearly with the amount of video.
Figure~\ref{fig:share} breaks down the labeling time of a pipeline with \fullslam on five representative public datasets.
Across all datasets, head-pose estimation accounts for 74\%--85\% of the labeling time.
Preprocessing the same video for a video generation model has no such stage: Cosmos Curator~\cite{nvidia2026cosmoscurator} takes 18$\times$ less GPU time on one hour of egocentric video (top bar of Figure~\ref{fig:share}).
In total, labeling one hour of video takes 1.1--1.4 GPU hours on an NVIDIA H200, so a corpus of one million hours~\cite{nvidia2026gr00t2,dyna2026dyna2} requires 1.1--1.4 million GPU hours, which costs \$8--11 million at current cloud prices~\cite{aws2026capacityblocks,google2026dwspricing}.

The obvious way to reduce this cost is to run SLAM on fewer frames and to interpolate the head poses in between.
This saves GPU time but loses accuracy: with SLAM on one frame in 20, interpolation yields 2.1--8.7$\times$ the rotation error of \fullslam on the five datasets (Figure~\ref{fig:motivation}).
A lighter SLAM system is the other obvious choice, but it also loses accuracy: DPV-SLAM~\cite{lipson2024dpvslam} is less accurate on three of our five datasets (\S\ref{sec:eval:acc}).
The goal is therefore to reduce the GPU cost of head-pose estimation without losing accuracy.

\subsection{Characteristics of Egocentric Manipulation Video}
\label{sec:bg:opportunity}

Egocentric manipulation video has two characteristics that SLAM on every frame does not exploit.

\begin{figure}[t]
  \centering
  \includegraphics[width=\columnwidth]{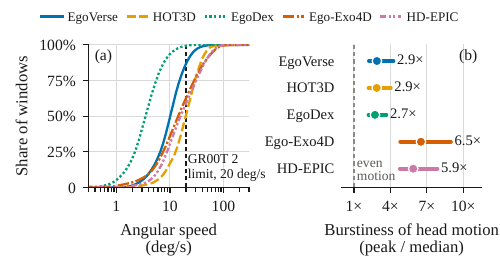}
  \caption{Head motion in five datasets.
    (a) Distribution of the angular speed of the head; the dashed line is the limit of the training-data filter of GR00T~2.
    (b) Burstiness: the ratio of the peak (95th-percentile) to the median angular speed within a clip; bars span the quartiles.}
  \label{fig:headspeed}
\end{figure}

\paragraph{Slow and uneven head motion.}
In egocentric manipulation video, the head moves slowly and unevenly, yet running SLAM on every frame spends the same effort regardless of head movement.
A person who manipulates objects keeps the workspace in view, so the head is expected to move slowly.
Figure~\ref{fig:headspeed}a confirms this expectation on the test clips of our five datasets: on every dataset, the median angular speed of the head is below 20$^\circ$/s, the limit that GR00T~2 applies when it selects training data~\cite{nvidia2026gr00t2}.
The median translational speed is 0.01--0.10\,m/s, also below GR00T~2's limit of 0.2\,m/s.
However, in aggregate, slow motion is not negligible: over a span of 20 frames, the head turns by 0.9$^\circ$--8.0$^\circ$ and moves by 0.4--4.1\,cm at the median, depending on the dataset.
The motion is also bursty: within a clip, the peak angular speed is 2.7--6.5$\times$ the median (Figure~\ref{fig:headspeed}b).

These observations suggest running SLAM on only a few frames, far apart while the head is nearly still and close together while it turns fast.
The frames in between cannot simply be interpolated (\S\ref{sec:bg:pipeline}), because the head does not move at a constant rate.
Their motion has to be measured, by a method much cheaper than SLAM.

\setcounter{topnumber}{1}
\paragraph{Motion vectors in the video file.}
The motion between two frames is usually computed from the decoded images as \emph{optical flow}~\cite{lucas1981iterative,kroeger2016dis}, the displacement of every pixel from one frame to the next.
The video file already stores a coarse version of it.
Video codecs such as H.264, HEVC and AV1~\cite{wiegand2003h264,sullivan2012hevc,han2021av1} compress a video by storing, for each block of a frame, a \emph{motion vector}: the displacement to a similar block in a reference frame.
They need no computation on the images.
Prior work has used them in place of optical flow for video recognition~\cite{wu2018coviar,zhang2016emvcnn,shou2019dmcnet} and to guide camera tracking~\cite{turner2023movslam,hilscher2026voca}.

Over a span of 20 frames and without any SLAM pose, motion vectors are about as accurate as optical flow and at least as accurate as interpolation on every dataset, with up to 51\% lower error (Figure~\ref{fig:motivation}).
Reading them takes one pass over the file on the CPU, so the head rotation of the whole video is known before any GPU work starts.
These rotations can thus act as an index into the video, showing where SLAM needs frames close together and where it can skip most frames (\S\ref{sec:design:anchor}).

\subsection{Challenges}
\label{sec:bg:challenges}

The two characteristics suggest a simple design: run SLAM on a few frames, and take the motion of all other frames from the motion vectors.
However, realizing this design poses three challenges.

\paragraph{Motion vectors are noisy and incomplete.}
The video encoder chooses them only to save bits, so they do not always follow the true motion, and many of them follow the hands and the objects instead of the head.
Their errors accumulate across frames, reaching 1.8--6.3$\times$ the rotation error of \fullslam (Figure~\ref{fig:motivation}).
They also give neither the position of the head nor a scale in meters, because the image shift that a translation causes depends on scene depth, which the file does not store.
How can they be turned into a reliable head rotation for every frame?

\paragraph{The SLAM frames need the right spacing.}
With even spacing, too few SLAM frames fall where the head turns fast.
Two consecutive SLAM frames then show different parts of the scene, and SLAM loses track.
With frames only where the head turns, long periods without a turn get none, although the position of the head still changes in them.
Where should the SLAM frames go?

\paragraph{The frames in between need accurate poses.}
Interpolation between the SLAM frames is not accurate enough (\S\ref{sec:bg:pipeline}), and classical pixel tracking on the CPU drifts and has no scale in meters.
How can these frames be tracked as accurately as SLAM, without using the GPU?

\section{\name Overview}
\label{sec:overview}

The key idea of \name follows from the two characteristics in Section~\ref{sec:bg:opportunity}: run SLAM only on a sparse set of \emph{anchor frames}, and compute all other poses on the CPU from the motion vectors in the video file.
\name addresses the three challenges of Section~\ref{sec:bg:challenges} with one technique each.
In this section, we describe where \name fits in a labeling pipeline, how it labels a video (\S\ref{sec:overview:arch}), and its interface (\S\ref{sec:overview:interface}).

\begin{figure}[t]
  \centering
  \includegraphics[width=\columnwidth]{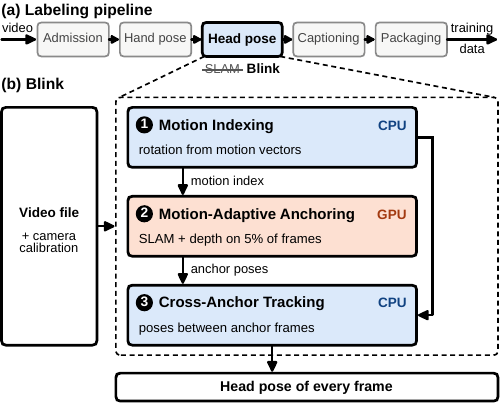}
  \caption{Overview of \name.
    (a) \name replaces SLAM in the head-pose stage of a labeling pipeline.
    (b) \name labels a video with three techniques.
    Only the anchor frames go to the GPU.}
  \label{fig:overview}
\vspace{\floatsep}
\begin{lstlisting}
>+ import blink>

  def label_dataset(raw_videos, cam):
    # The one parameter: the SLAM rate
>+   labeler = blink.Labeler(camera=cam, slam_rate=0.05)>

    for video in admit(raw_videos):
      hands = hand_pose(video)
      # Head pose of every frame, in meters
<-     head = slam(video, cam)<
>+     head = labeler.head_pose(video)>
      text = caption(video)
      yield package(video, hands, head, text)

  # Train on the labeled videos
  foundation_model.train(label_dataset(raw_videos, cam))
\end{lstlisting}
  \caption{\name is a drop-in replacement for SLAM in a labeling pipeline: one call changes, and the input and output stay the same.}
\label{lst:usage}
\end{figure}

\subsection{Architecture}
\label{sec:overview:arch}

\name is a drop-in replacement for SLAM in the head-pose stage of a labeling pipeline (\cref{fig:overview}a).
It takes the same video and returns the head pose in every frame, and all other stages stay unchanged.
It labels a video with three techniques, one for each challenge of Section~\ref{sec:bg:challenges} (\cref{fig:overview}b).

\circled{1} \textbf{\indexing.}
\name reads the motion vectors of the video in one pass on the CPU and turns them into a head rotation for every frame, the \emph{motion index} (\S\ref{sec:design:mv}).

\begin{figure*}[t]
  \begin{minipage}[t]{\columnwidth}
    \vspace{0pt}
  \centering
  \includegraphics[width=\columnwidth]{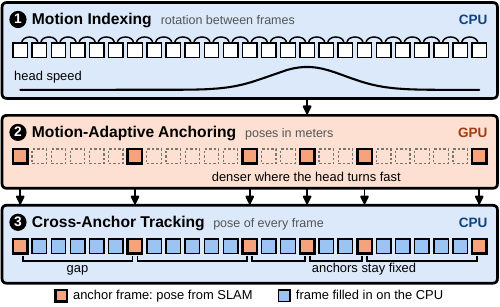}
  \caption{The three techniques of \name on a video of 25 frames: \indexing estimates the rotation between frames, \anchoring runs SLAM on the anchor frames, and \tracking computes the poses of all other frames with the anchor frames fixed.}
  \label{fig:phases}
  \end{minipage}\hfill
  \begin{minipage}[t]{\columnwidth}
    \vspace{0pt}
  \centering
  \includegraphics[width=\columnwidth]{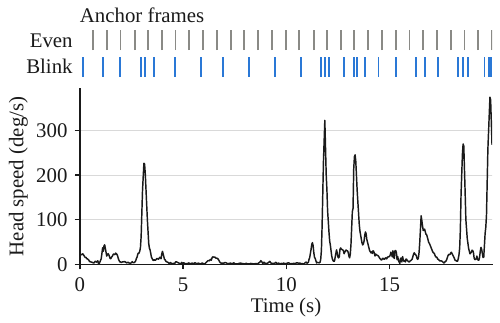}
  \caption{Anchor frames on 20 seconds of an HD-EPIC video at a SLAM rate of 5\%.
    With the same number of anchor frames as even spacing, \name places them closer together where the head turns fast.}
  \label{fig:placement}
  \end{minipage}
\end{figure*}

\circled{2} \textbf{\anchoring.}
\name uses the motion index to choose a small share of the frames as anchor frames, closer together where the head turns fast.
It runs SLAM and a monocular depth network on these frames only, which gives each an \emph{anchor pose} in meters (\S\ref{sec:design:anchor}).

\circled{3} \textbf{\tracking.}
The frames between two neighboring anchor frames form a \emph{gap}.
\name computes their poses on the CPU, starting from the motion index and the \egonet, a small network that we introduce, and refining this guess with classical pixel tracking between the two fixed anchor poses (\S\ref{sec:design:track}).

The CPU and GPU work of \name can be disaggregated: only the anchor frames need a GPU server, while \indexing and \tracking can run on CPU-only machines (\S\ref{sec:impl}).

\subsection{Interface}
\label{sec:overview:interface}

\name keeps the interface of the SLAM stage that it replaces.
It takes a video and the camera calibration and returns one pose per frame: a rotation and a position in meters.
It needs no inertial sensor, no depth sensor and no ground-truth pose; its small network is trained only on SLAM poses (\S\ref{sec:design:track}).
\Cref{lst:usage} shows the change in a labeling pipeline: the call to SLAM becomes a call to \name.
A single parameter, the \emph{SLAM rate}, sets the share of frames that become anchor frames and, with it, the GPU cost: at 5\%, SLAM runs on one frame in 20 on average.
A lower SLAM rate uses less GPU time but leaves longer gaps between the anchor frames for \tracking to cover.
We use 5\% by default and also evaluate 10\% and 2\% (\S\ref{sec:eval}).

\section{Design}
\label{sec:design}

\name must produce head poses that are as accurate as those of \fullslam, while processing only the anchor frames on the GPU.
Each of its three techniques addresses one challenge of Section~\ref{sec:bg:challenges}: \indexing (\S\ref{sec:design:mv}), \anchoring (\S\ref{sec:design:anchor}), and \tracking (\S\ref{sec:design:track}).
\Cref{fig:phases} illustrates them on a short video.

\subsection{\indexing}
\label{sec:design:mv}

\indexing computes the \emph{motion index}: the rotation of the head from each frame to the next, on the CPU and before SLAM runs.
\name uses it in three places: to decide where the anchor frames go (\S\ref{sec:design:anchor}), as the starting point of \tracking, and to continue the poses where SLAM loses track (\S\ref{sec:design:track}).

Its only input is the motion vectors in the video file.
Video codecs such as H.264, H.265 and AV1~\cite{wiegand2003h264,sullivan2012hevc,han2021av1} compress a frame block by block.
For each block, they store a \emph{motion vector}, which points to a similar block in another frame, the \emph{reference frame} (\S\ref{sec:bg:opportunity}).
When the head turns, the whole image shifts, and the motion vectors record this shift.

Two problems prevent reading the rotation directly from the vectors.
First, many vectors do not show head motion: a vector on a moving hand or object follows that object, and on a plain surface such as a wall the encoder picks whichever similar block is cheapest to store.
Second, the reference frame is not always the previous frame; it can lie several frames earlier or even later in the video, so the vectors do not give the motion from each frame to the next.
\indexing solves each problem with one step: a robust fit that extracts the head rotation between a frame and a reference frame despite the misleading vectors, and a second step that combines these fits into one rotation per frame.

\paragraph{Robust rotation fit.}
The fit relies on a property of rotation: when a camera only rotates, the viewing ray of every scene point turns by the same amount, whatever the distance of the point.
The vectors on the static scene therefore agree on one rotation, that of the head, while the vectors on hands and objects do not.
A change of position, in contrast, moves near points more than far ones, so it cannot be read from the vectors without the depth of the scene.
The motion index therefore contains the rotation only; the position comes from SLAM at the anchor frames (\S\ref{sec:design:anchor}) and from tracking between them (\S\ref{sec:design:track}).
Between neighboring frames the position of the head changes little, so a single rotation explains most of the vectors between a frame and its reference.

Let motion vector $m$ displace the block at pixel $u_m$ by $v_m$, and let $x_m = \pi^{-1}(u_m)$ and $y_m = \pi^{-1}(u_m + v_m)$ be the viewing rays of the two pixels under the camera model $\pi$.
For each frame and each of its reference frames, \indexing fits one rotation to all motion vectors between them:
\begin{equation}
  \hat{R} = \arg\min_{R \in SO(3)} \sum_{m} w_m \, \angle\!\left(x_m,\, R\, y_m\right),
  \label{eq:fit}
\end{equation}
where $w_m$ is the area of the block and $\angle(\cdot,\cdot)$ is the angle between two rays.
Weighting by area makes every pixel count equally, whatever the size of its block.
The objective sums the angles themselves, an L1 loss, which bounds the influence of every vector; the vectors on hands, on moving objects, and on surfaces without texture thus cannot dominate the fit.

\paragraph{From fits to the motion index.}
A frame can have several reference frames, earlier or later in the video, so the fits do not directly give the rotation from each frame to the next.
The second step solves for one rotation vector $\delta_t \in \mathbb{R}^3$ per frame $t$, whose length is the angle of the rotation from frame $t-1$ to frame $t$, for all frames together in one linear least-squares problem per video: the vectors of the frames that a fit spans must add up to the rotation of this fit.
The sequence $\delta_1, \dots, \delta_T$ is the motion index.
Both steps use only the position, the size and the motion vector of each block, which every codec stores, and thus apply unchanged to the five codecs that \name reads~(\S\ref{sec:impl}).

\subsection{\anchoring}
\label{sec:design:anchor}

\begin{figure}[t]
  \centering
  \includegraphics[width=\columnwidth]{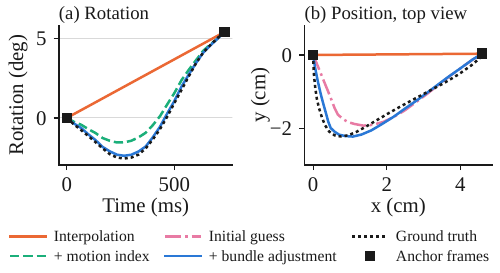}
  \caption{One gap between two anchor frames of an EgoVerse video, as each step of \name is added: (a) the head rotation and (b) the head position seen from above.
    Interpolation joins the two anchor frames by a straight line.
    The motion index recovers the turn of the head but not its position.
    \tracking recovers the position in two steps: the initial guess and the bundle~\mbox{adjustment}.}
\label{fig:gap}
\end{figure}

The motion index has two limits: it holds no position, and the errors of its rotations add up over the video (\S\ref{sec:bg:challenges}).
\anchoring addresses both by running SLAM on the anchor frames only, which gives each anchor frame a position in meters and a pose whose error does not accumulate.
The difficulty is that SLAM can track a frame only if it overlaps with the frames before it.
Head motion is bursty (\S\ref{sec:bg:opportunity}): the head is nearly still for most of the time and turns quickly for short periods, for example when the wearer looks from the table to a shelf (\cref{fig:placement}).
With evenly spaced anchor frames, consecutive anchor frames in such a period show different parts of the scene, so SLAM
could lose track (\S\ref{sec:design:track}).
While SLAM can also decide by itself which frames to keep, this requires processing every frame, which is the cost
that \name aims to avoid.

\setcounter{topnumber}{2}

\paragraph{Placement by the motion index.}
The motion index tells how fast the head turns in every frame, on the CPU and before SLAM runs.
\name therefore places the anchor frames closer together where the head turns fast and farther apart where it is nearly still.
Since their number stays the same, the placement adds no frames for SLAM to process.
For a video of $T$ frames, it assigns each frame $t$ a cost
\begin{equation}
  q_t = \alpha\, \frac{\lVert \delta_t \rVert}{\bar{\delta}} + (1 - \alpha),
  \qquad \bar{\delta} = \frac{1}{T} \sum_{s=1}^{T} \lVert \delta_s \rVert ,
  \label{eq:cost}
\end{equation}
with a weight $\alpha \in [0, 1]$, and places the anchor frames at equal steps of the cost accumulated along the video, from the first frame to the last (\cref{fig:placement}).
Even spacing ($\alpha = 0$) bounds only the length of a gap, and spacing by equal rotation ($\alpha = 1$) bounds only its rotation: a period in which the head does not turn then receives no anchor frame, although its position may change.
We use $\alpha = 1/2$, which bounds both: no gap is longer than twice the average gap, about 40 frames at a SLAM rate of 5\%, and in no gap does the head turn more than twice as much as in an average gap, as measured by the motion index (proof in \cref{app:design:anchor}).

At the same number of anchor frames, this placement makes SLAM lose track several times less often than even spacing on the datasets with the burstiest head motion (\S\ref{sec:eval:ablation}).

\subsection{\tracking}
\label{sec:design:track}

After \anchoring, only the anchor frames have a pose; the frames in the gap between two anchor frames have none.
The naive solution is to interpolate across the gap, but interpolation is inaccurate, because the head does not move at a constant rate (\S\ref{sec:bg:pipeline}).
\tracking instead computes these poses on the CPU, in two steps (\cref{fig:gap}).
It first forms an initial guess of the trajectory across the gap from the motion index and the \egonet (\S\ref{sec:overview:arch}).
It then refines this guess with classical pixel tracking and bundle adjustment, while the two anchor poses stay fixed.

\paragraph{Motion trajectory estimation: rotation.}
Consider a gap between two anchor frames $a$ and $b$.
The motion index holds the rotation of the head from each frame to the next (\S\ref{sec:design:mv}), so \tracking starts from the anchor pose of $a$ and adds up these rotations frame by frame until it reaches $b$.
If the motion index were exact, the sum would arrive at the rotation that SLAM gave for $b$.
In practice, each rotation carries a small error and the errors add up.
As a result, the sum misses the anchor pose of $b$ by a small difference.
This difference is known exactly, because SLAM gives the rotation at $b$.
\tracking therefore distributes it evenly over the frames of the gap, so that the rotations agree with both anchor poses.
Unlike interpolation, which turns the head at a constant rate from $a$ to $b$, the result follows how the head turned inside the gap (\cref{fig:gap}a).
The step costs almost nothing, because the motion index was already computed to place the anchor frames (\S\ref{sec:design:anchor}).

\paragraph{Motion trajectory estimation: position.}
Since the motion index holds no position, the position of each frame must be estimated in another way.
A naive solution is a straight line between the two anchor positions.
However, the head turns about the neck, and the camera thus moves along an arc whenever the head turns (\cref{fig:gap}b).
How far the arc bends depends on how the head turns, which the motion index provides, and on where the device sits on the head and on the activity, which are hard to model by hand.
\name therefore learns the bend with a small network, the \egonet.
For each frame of the gap, the network reads the rotation from the motion index and the properties of the gap, such as its length and the displacement between its two anchor poses, and predicts how far the camera lies from the straight line.
Labeling is offline, so the network reads the whole gap at once, and its prediction for a frame uses the frames after it as well as those before it.
By construction, the predicted offset is zero at both anchor frames, so the trajectory always passes through both anchor poses.

\name trains the network without ground truth, using only the anchor poses that \anchoring produces.
The method, which we call \emph{anchor dropout}, hides some of the anchor frames of a video and trains the network to predict their SLAM poses from the remaining anchor frames.
This is the same task as in labeling.
The network is small and trains quickly, in about one GPU hour per dataset on average (\S\ref{sec:eval:ablation}).
Together, the estimated rotations and positions form the \emph{initial guess} for the gap.
It reads no image, so computing it takes only about 0.01 CPU-seconds per second of video.

\paragraph{Refining the trajectory.}
The initial guess is only a prediction: its rotations inherit the noise of the motion vectors, and its positions follow how a head typically moves, which can differ from how the head moved in this gap.
\tracking therefore corrects it with the images of the gap.
We use classical pixel tracking~\cite{lucas1981iterative,kroeger2016dis} to follow a grid of image points across the frames, and bundle adjustment~\cite{triggs2000bundle} to adjust the poses until every point projects onto the pixels where it was tracked.
A point on a moving hand would mislead the adjustment, so \tracking discards a point that moves much more than the rotation of the head explains.
The two anchor poses stay fixed throughout, which gives the result its scale in meters and keeps its drift within the gap (\cref{app:design:track}).

\paragraph{Missing or wrong anchor poses.}
SLAM sometimes loses track on the anchor frames, or returns a wrong anchor pose.
\name detects a wrong pose when its trajectory breaks a physical limit of head motion (\S\ref{sec:eval:setup}), and discards it.
It can recover the affected frames because anchor frames surround them: with consecutive anchor frames $a$, $b$ and $c$, if the pose of $b$ is missing or wrong, \name continues the trajectory forward from $a$ and backward from $c$, with the rotations from the motion index, and blends the two.
It then refines these frames with the same bundle adjustment (\cref{app:design:failures}).

\section{Implementation}
\label{sec:impl}

We implemented \name in about 8{,}500 lines of Python.
It reads motion vectors and decodes frames with FFmpeg's libavcodec~\cite{ffmpeg} through PyAV~\cite{pyav}, computes optical flow with the DIS implementation~\cite{kroeger2016dis} of OpenCV~\cite{bradski2000opencv}, solves its linear systems with NumPy~\cite{harris2020numpy} and SciPy~\cite{virtanen2020scipy}, and runs its small network with PyTorch~\cite{paszke2019pytorch}; \anchoring runs MASt3R-SLAM~\cite{murai2025mast3rslam} and MoGe-2~\cite{wang2025moge2}.

\paragraph{Motion vector reader.}
\name modifies FFmpeg to build one unified reader interface for five common codecs (H.264~\cite{wiegand2003h264}, H.265~\cite{sullivan2012hevc}, MPEG-4 Part~2, VP9 and AV1~\cite{han2021av1}), and the reader supports reading one video in parallel on many CPU cores.
FFmpeg exports the motion vectors of H.264 and MPEG-4 Part~2 only; we extend its H.265 and VP9 decoders and the AV1 decoder dav1d~\cite{dav1d} to export theirs.
On every block that we compared, each extended decoder returns the same motion vectors as an independent decoder (libde265, libvpx and libaom).
\indexing maps each block to a viewing ray, so it reads the motion vectors of fisheye video directly, without re-encoding.
For parallel reading, it decodes the pieces of a video on separate cores, each from the keyframe before it.
A keyframe does not depend on any other frame, so the pieces can be decoded independently.
The decoder still reconstructs every frame; including this, \indexing takes 0.16--0.70 CPU-seconds per second of video, faster than real time on one core (\cref{tab:implcost}).

\paragraph{Disaggregated CPU and GPU work.}
\name is built so that its CPU and GPU work can be disaggregated: GPU servers run only SLAM and the depth network, and everything else runs on CPU-only machines.
It runs as five commands over a batch of videos (\indexing, anchor frame selection, SLAM, the depth network, and \tracking), which exchange nothing but one file per video.
The CPU commands run one single-threaded worker per core, and SLAM runs two workers per GPU; workers on several servers take videos from the same list.
Each file is written under a temporary name and renamed on completion, so an interrupted run continues with the missing videos.
The CPU commands are deterministic: the same anchor poses give bit-identical poses, independent of the number of workers.
Each worker is single-threaded and shares nothing with the others, so the result for a video does not depend on what runs beside it.

\paragraph{On-demand optical flow.}
\name computes an optical flow field only when \tracking reads it.
At a SLAM rate of 5\% this is 25\%--27\% of the fields, and the poses are bit-identical.
\tracking follows each point in steps of four frames.

\paragraph{Memory-efficient solver.}
\name lowers the peak memory of a worker on a 60-second video from 6.1 to 1.7\,GB, so all 64 workers fit into the free memory of our 64-core server, where only 40 did before.
Because the equations of the bundle adjustment (\S\ref{sec:design:track}) link only frames that are close in time, its matrix is banded, and \name stores and factorizes the non-zero band.
Together with on-demand optical flow, this reduces the CPU time of \tracking by 44\%--68\% per worker, and the poses change by less than $10^{-9}$\,m and $10^{-9}$\,rad.

\paragraph{NUMA-aware pinning.}
\name pins each worker to one physical core and allocates its memory on the NUMA node of that core, which lowers the time of \tracking on a full server by a further 14\%--31\% and leaves the poses unchanged.
Without pinning, the operating system is free to move workers between the eight NUMA nodes of our server, away from their memory, which slows \tracking once all cores are busy.

\paragraph{Use of coding agents.}
We developed \name with the assistance of AI coding agents (Claude Code, Codex and Gemini).
Under the direction of the authors, the agents wrote most of the code and ran the experiments.
The authors chose the design, specified every experiment, and decided what enters the paper.
To ensure correctness, we do not rely on reading the agents' code alone.
Every optimization is checked against the poses without it, the motion vector reader is checked against independent decoders, and all accuracy results are measured against ground truth.

\begin{figure*}[t]
  \centering
  \footnotesize
  \setlength{\tabcolsep}{4.5pt}
  \captionof{table}{The five datasets of the evaluation and their test clips. fps: frames per second. Bitrate: median over the video files (on HOT3D and EgoDex over a sample of 150 to 200 files, on Ego-Exo4D over 120 takes).}
  \label{tab:datasets}
  \resizebox{\textwidth}{!}{\begin{tabular}{@{}lllrlrrlr@{}}
    \toprule
            &        &            &     & Video & Bitrate, & Clip length (s), & Content of     & Test  \\
    Dataset & Device & Resolution & fps & codec & Mbit/s   & median (range)   & the test clips & clips \\
    \midrule
    EgoVerse  & Aria glasses     & 640$\times$480                & 30 & H.264             & 0.6 & 4.7 (0.07--337.4) & 8 tasks, 1{,}586 episodes     & 33{,}550  \\
    HOT3D     & Aria glasses     & 1408$\times$1408               & 30 & H.264$^{\dagger}$ & 6.0 & 5.0 (fixed)       & 33 objects, 97 sequences      & 938       \\
    EgoDex    & Apple Vision Pro & 1920$\times$1080              & 30 & MPEG-4 Part 2     & 4.2 & 5.8 (1.1--178.8)  & 118 tasks, 335{,}992 episodes & 335{,}992 \\
    Ego-Exo4D & Aria glasses     & 1408$\times$1408               & 30 & H.264             & 5.6 & 60.0 (15.0--60.0) & 21 activities, 1{,}112 takes  & 6{,}640   \\
    HD-EPIC   & Aria glasses     & 1408$\times$1408               & 30 & H.264             & 6.7 & 60.0 (fixed)      & 9 kitchens, 110 videos        & 1{,}612   \\
    \midrule
    Total     &                  &                               &    &                   &     &                   &                               & 378{,}732 \\
    \bottomrule
  \end{tabular}}

  \vspace{2pt}
  {\footnotesize
  $^{\dagger}$\,HOT3D is released as JPEG frames; we encode them with libx264 at its default settings.\par}
\par\vspace{8pt}
  \centering
  \includegraphics[width=\textwidth]{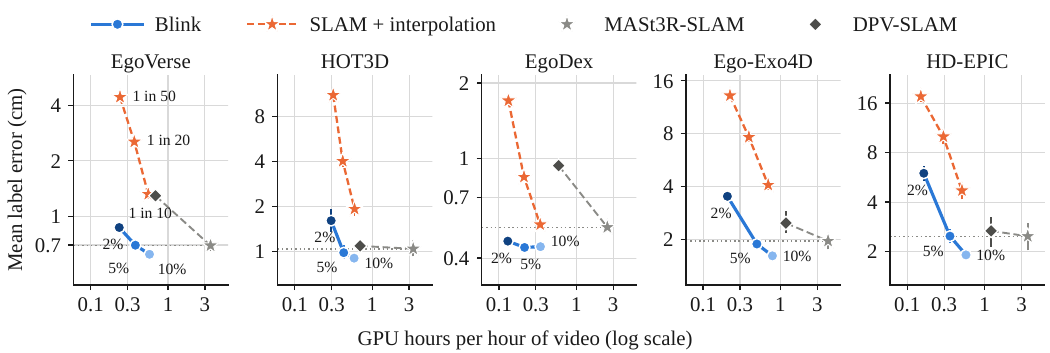}
  \captionof{figure}{Label error against GPU time on the test clips of five datasets, on logarithmic axes; the lower left is better.
    The numbers at the points are the SLAM rate of \name and the share of frames that SLAM + interpolation gives to SLAM.
    The dotted line marks the error of MASt3R-SLAM, and the bars are 95\% confidence intervals.
    }
  \label{fig:acccost}
\end{figure*}

\begin{figure*}[t]
  \begin{minipage}[t]{\columnwidth}
    \vspace{0pt}
  \centering
  \includegraphics[width=\columnwidth]{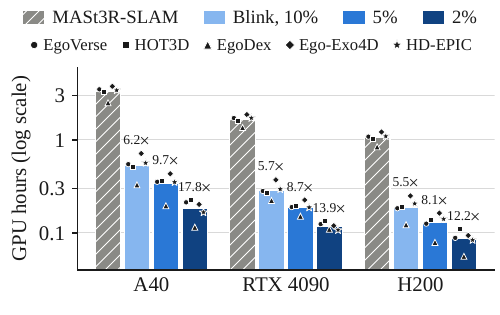}
  \caption{GPU hours of head-pose estimation per hour of video on three GPU models.
Bars are the mean over the five datasets and symbols the single datasets; the number above a bar is the gain over MASt3R-SLAM on the same GPU.}
  \label{fig:gpus}
  \end{minipage}\hfill
  \begin{minipage}[t]{\columnwidth}
    \vspace{0pt}
  \centering
  \includegraphics[width=\columnwidth]{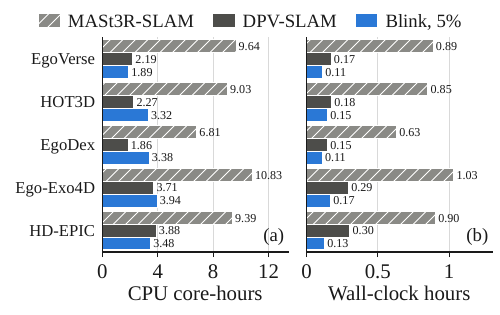}
  \caption{Resources of head-pose estimation for one hour of video on a server with four A40 GPUs: (a) CPU core-hours over all stages of each system and (b) wall-clock time with the stages run one after the other.}
\label{fig:resources}
  \end{minipage}
\end{figure*}

\begin{figure}[t]
  \centering
  \includegraphics[width=\columnwidth]{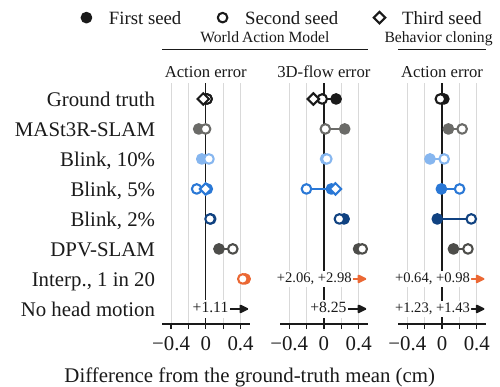}
  \caption{Error of two robot models trained on head-pose labels from different sources: EgoWAM, a world action model (left and middle), and a behavior-cloning policy (right).
    Values are on held-out human episodes, as the difference from the mean of the models trained on ground-truth labels.
    Each symbol is one training seed; values beyond the axis are written at its edge.
    Interp., 1 in 20 is SLAM + interpolation on 1 in 20 frames.}
\label{fig:train}
\end{figure}

\begin{figure*}[t]
  \centering
  \includegraphics[width=\textwidth]{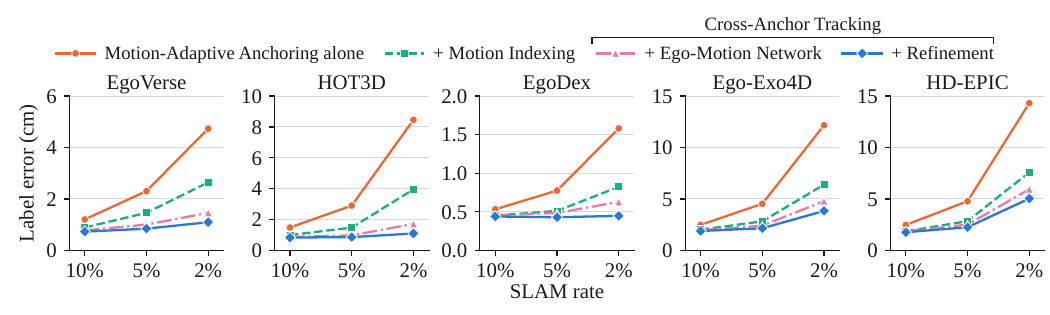}
  \caption{Label error on 12{,}149 of the 378{,}732 test clips when the parts of \name are added one at a time.
\anchoring alone interpolates the head poses between the anchor frames; with the refinement, the system is complete.
    The vertical scale differs between the datasets.}
\label{fig:ablation}
\end{figure*}

\section{Evaluation}
\label{sec:eval}

We evaluate \name on 378{,}732 test clips from five public egocentric datasets.
Our main baseline is MASt3R-SLAM~\cite{murai2025mast3rslam} on every frame (\S\ref{sec:eval:setup}).
Unless stated otherwise, \name runs at its default SLAM rate of 5\%.
Our key results are:
\begin{denseitemize}
  \item \name is cheaper and faster. It needs 7.9--11.8$\times$ fewer GPU hours than MASt3R-SLAM and makes the whole labeling pipeline 2.6--4.1$\times$ faster (\S\ref{sec:eval:perf}).
  \item \name is as accurate as MASt3R-SLAM. At a SLAM rate of 10\%, its label error is up to 22\% lower (\S\ref{sec:eval:acc}).
  \item Robot models trained on labels from \name are as accurate as models trained on MASt3R-SLAM labels (\S\ref{sec:eval:train}).
  \item \name is also cheaper and more accurate than DPV-SLAM~\cite{lipson2024dpvslam}, a lighter SLAM system: DPV-SLAM needs 1.6--3.4$\times$ more GPU hours, and its label error is 1.1--2.1$\times$ as high (\S\ref{sec:eval:perf}, \S\ref{sec:eval:acc}).
  \item Each technique of \name contributes to its accuracy (\S\ref{sec:eval:ablation}), and the accuracy holds across video codecs (\S\ref{sec:eval:encoding}).
\end{denseitemize}

\subsection{Setup}
\label{sec:eval:setup}

\textbf{Datasets.} We use five representative public egocentric datasets: EgoVerse~\cite{punamiya2026egoverse}, HOT3D~\cite{banerjee2025hot3d}, EgoDex~\cite{hoque2025egodex}, Ego-Exo4D~\cite{grauman2024egoexo4d} and HD-EPIC~\cite{perrett2025hdepic} (\cref{tab:datasets}).
They differ in recording device, resolution (640$\times$480 to 1920$\times$1080), video codec and bitrate (0.6--6.7\,Mbit/s), in clip length (from under a second to more than five minutes), and in content, from tabletop manipulation tasks to kitchen activities.
We choose them because their recording devices also provide the head pose from dedicated tracking sensors, which serves as ground truth; \name and all baselines read only the video, as they would for a camera without such sensors.
The video that existing pipelines label has no such pose, which is why they estimate it with SLAM from the video alone~\cite{li2025vitra,zheng2026egoscale,jeong2026huro,huang2025vipe}.
In total, we evaluate on 378{,}732 test clips, 1{,}019 hours of video; separate development clips were used to build \name.

\textbf{Testbed.} We use six servers, each with four NVIDIA A40 GPUs and two AMD EPYC 7513 CPUs (64 cores), one NVIDIA H200 cloud server with an Intel Xeon Platinum 8488C (192 vCPUs), and one NVIDIA RTX 4090 workstation with an Intel Core i9-13900K (24 cores).

\textbf{Baselines.} We compare \name with three baselines.
\begin{denseitemize}
  \item \textbf{MASt3R-SLAM}~\cite{murai2025mast3rslam}, a dense learned SLAM system of the class that existing pipelines run~\cite{li2025vitra,jeong2026huro}, run on every frame.
\item \textbf{DPV-SLAM}~\cite{lipson2024dpvslam}, an efficient and lightweight learned SLAM system, also run on every frame.
\item \textbf{SLAM + interpolation}, which runs MASt3R-SLAM on evenly spaced frames and interpolates the head poses of the frames in between.
    We run it on 1 in 10, 1 in 20 and 1 in 50 frames, so that it uses about the same GPU hours as \name at SLAM rates of 10\%, 5\% and 2\%.
\end{denseitemize}
\name and all baselines use the same depth network, MoGe-2~\cite{wang2025moge2}.
\name labels all 378{,}732 test clips.
The baselines label a sample of 22\% of them (84{,}033), drawn mostly at random, because \fullslam on all of them would cost too many GPU hours; every comparison with a baseline uses these clips.

\textbf{Configuration.} We evaluate \name at SLAM rates of 10\%, 5\% (the default) and 2\%.
The \egonet is trained once for each dataset, in about one hour on one A40 GPU~(\S\ref{sec:eval:ablation}).

\textbf{Robot models.} We train two robot models on the EgoVerse fold-clothes task: EgoWAM~\cite{li2026egowam}, a world action model that predicts actions and 3D flow, and a behavior-cloning policy~\cite{kareer2024egomimic} that predicts actions only (\cref{app:train}).

\textbf{Metrics.} We report three metrics.
\begin{denseitemize}
  \item \textbf{GPU cost}: the GPU hours needed to label one hour of video.
  \item \textbf{Label error (cm)}: how far the estimated head poses shift a point at hand distance in front of the camera over one second.
We use this metric because robot training labels have the same form: they give the hand positions relative to the head over the next second, so an error in the head pose becomes an error of this size in the label.
    We report the mean.

\item \textbf{Model error (cm)}: the action error and the 3D-flow error of EgoWAM~\cite{li2026egowam} on held-out episodes.
\end{denseitemize}

We check every trajectory from \name and baseline against the physical limits of head motion: a head does not move by half a meter from one frame to the next (\cref{app:setup}).
  A clip whose trajectory violates a limit is scored with a static~head.

\subsection{Performance}
\label{sec:eval:perf}

We compare the GPU hours across systems (\cref{fig:acccost}) and across GPUs (\cref{fig:gpus}), and then report the CPU and wall-clock time (\cref{fig:resources}).

\paragraph{\name is the only system that is both cheap and accurate.}
On all five datasets, \name lies in the lower-left corner of \cref{fig:acccost}.
MASt3R-SLAM is as accurate but takes 7.9--11.8$\times$ more GPU hours.
DPV-SLAM takes 1.6--3.4$\times$ more GPU hours than \name and is less accurate.
SLAM + interpolation on 1 in 20 frames takes about as many GPU hours as \name, but its label error is 1.6--4.0$\times$ the error of MASt3R-SLAM.
The gain is largest on EgoDex: the head is almost still there, so the anchor frames show nearly the same scene and SLAM has less work on each of them.

\paragraph{The gain holds on other GPUs.}
Besides the A40, we evaluate on an NVIDIA H200, a high-performance server GPU, and on an NVIDIA RTX 4090, a consumer-grade GPU (\cref{fig:gpus}).
On both, \name takes 7.4--10.7$\times$ fewer GPU hours than MASt3R-SLAM, which shows that the gain holds from a consumer-grade GPU to a datacenter GPU.
The saving comes from the number of frames that SLAM processes, which does not depend on the GPU.

\paragraph{CPU and wall-clock cost.}
Because only SLAM and the depth network need a GPU, the CPU and GPU work of \name can be disaggregated.
\indexing and \tracking can then run on cheaper and more scalable CPU-only machines, and the GPU servers are paid for only while SLAM and the depth network run (\S\ref{sec:impl}).
Over all stages, \name takes 2.0--5.1$\times$ fewer CPU core-hours than MASt3R-SLAM (\cref{fig:resources}a).
Even when the CPU and GPU stages all run on the same server, head-pose estimation with \name is still 5.7--7.9$\times$ faster than with MASt3R-SLAM and 1.2--2.4$\times$ faster than with the less accurate DPV-SLAM (\cref{fig:resources}b).
Its share of the labeling time drops from 74\%--86\% to 28\%--48\%, which makes the whole labeling pipeline 2.6--4.1$\times$ faster.
At reserved H200 cloud prices~\cite{aws2026capacityblocks,google2026dwspricing}, labeling one million hours of video then costs \$2.4--4.0 million instead of \$7.8--11.4 million.

\subsection{Accuracy}
\label{sec:eval:acc}

We now examine whether these savings come at the cost of accuracy; the vertical axis of \cref{fig:acccost} gives the label error of each system.

\paragraph{\name is as accurate as MASt3R-SLAM.}
Its label error matches the error of MASt3R-SLAM on all five datasets, while the error of DPV-SLAM is 1.1--2.1$\times$ the error of \name.
The head moves little between two anchor frames (\cref{fig:headspeed}a), so \name can measure this motion on the CPU, and the anchor frames on both sides keep the measurement from drifting.
In contrast, with the same share of frames given to SLAM, the label error of SLAM + interpolation is 1.6--4.0$\times$ the error of MASt3R-SLAM.

\paragraph{The SLAM rate allows trading accuracy for GPU time.}
At a SLAM rate of 10\%, \name takes 5.2--7.3$\times$ fewer GPU hours than MASt3R-SLAM, and its label error is lower on all five datasets, by up to 22\%.
Two effects explain this.
First, \name achieves very high accuracy between two anchor frames with its trajectory estimation and refinement (\S\ref{sec:design:track}).
Second, SLAM loses track easily on long videos: on every frame, it fails on about 2\% of the minute-long clips of Ego-Exo4D and HD-EPIC, while \name detects such failures on its anchor frames and recovers from them (\S\ref{sec:design:track}).
Even at a SLAM rate of 2\%, \name is still more accurate than MASt3R-SLAM on EgoDex, where the head is almost still.
\name thus gives users a knob to trade GPU time for higher accuracy if~needed.

\subsection{Impact on Downstream Robot Models}
\label{sec:eval:train}

Since head-pose labels are used to train robot models, we also evaluate their impact on training.
We train the two robot models of Section~\ref{sec:eval:setup} with labels from ground truth, from MASt3R-SLAM, from \name and from the other baselines, and once with no head motion in the labels, and score them on held-out episodes (\cref{fig:train}).
Each training run takes 100--145 GPU hours on four A40 GPUs, and the 33 runs of \cref{fig:train} take about 4{,}000 GPU hours in total.

\begin{table}[t]
  \centering
  \footnotesize
  \setlength{\tabcolsep}{4.5pt}
  \caption{Label error of \name and number of times SLAM loses track, with evenly spaced anchor frames (even) and with its own placement (placed), at the same number of anchor frames, on the test clips of \cref{fig:ablation}.}
\label{tab:placement}
  \begin{tabular}{@{}llrrrrrr@{}}
    \toprule
              &         & \multicolumn{3}{c}{Label error (cm)} & \multicolumn{3}{c}{Track losses} \\
    \cmidrule(lr){3-5} \cmidrule(l){6-8}
    Dataset   & Spacing & 10\% & 5\% & 2\% & 10\% & 5\% & 2\% \\
    \midrule
    HD-EPIC   & even    & 2.26 & 3.75 & 6.06 & 486 & 842 & 901 \\
              & placed  & 1.77 & 2.25 & 5.04 & 103 & 278 & 754 \\
    Ego-Exo4D & even    & 2.31 & 3.25 & 4.62 & 516 & 925 & 967 \\
              & placed  & 1.89 & 2.15 & 3.84 &  99 & 298 & 871 \\
    EgoVerse  & even    & 0.78 & 0.88 & 1.11 & 714 & 837 & 483 \\
              & placed  & 0.73 & 0.85 & 1.10 & 598 & 727 & 456 \\
    \bottomrule
  \end{tabular}
\end{table}

\paragraph{Training on \name labels loses no model accuracy.}
The models trained with no head motion are by far the worst, and those trained on labels from SLAM + interpolation are also far from the models trained on ground-truth labels, so accurate head poses are necessary for training.
Without the head motion, a label cannot tell whether a hand moved or the camera did.
With labels from \name at SLAM rates of 10\% and 5\%, both models are as accurate as with labels from MASt3R-SLAM, the most accurate SLAM baseline, and EgoWAM is more accurate than with DPV-SLAM labels.
Even at a SLAM rate of 2\%, EgoWAM stays close to the models trained on MASt3R-SLAM labels and ahead of the models trained on DPV-SLAM labels.
This is because a model inherits the error of its labels, and the label error of \name matches that of MASt3R-SLAM (\S\ref{sec:eval:acc}).
These experiments show that \name saves the GPU hours of labeling without lowering the accuracy of the models trained on its labels.

\subsection{Ablation Study}
\label{sec:eval:ablation}

We ablate the three techniques of \name (\S\ref{sec:design}) on 12{,}149 of the 378{,}732 test clips: we add them one at a time (\cref{fig:ablation}) and replace its anchor placement with even spacing (\cref{tab:placement}).
We then evaluate the \egonet on its own (\cref{tab:egonet}).

\paragraph{Every technique contributes to the accuracy.}
With \anchoring alone, \name has to interpolate the head poses between the anchor frames, and its label error is 1.8--3.4$\times$ the error of the complete system.
Interpolation assumes that the head moves at a constant rate between two anchor frames, which does not hold for bursty head motion (\cref{fig:headspeed}b).
\indexing lowers the label error by 34\%--49\%, because it supplies the head rotation of every frame between two anchor frames.
The motion index, however, holds no position, and its rotations carry the noise of the motion vectors.
\tracking, with the \egonet and the refinement, lowers the error by a further 16\%--42\%, as the network adds the missing positions and the refinement corrects the trajectory with the images of the gap.
At a SLAM rate of 2\% this grows to 34\%--72\%, because the gaps between the anchor frames get longer.
The anchor placement matters most on HD-EPIC and Ego-Exo4D, where the head motion is burstiest: against even spacing at SLAM rates of 10\% and 5\%, SLAM loses track 3.0--5.2$\times$ less often, and the label error is up to 40\% lower (\cref{tab:placement}).
With even spacing, too few anchor frames fall into the short periods in which the head turns fast, so that consecutive anchor frames show different parts of the scene.
On EgoVerse, where the head moves slowly, the placement changes the label error by at most 7\%.
Overall, all three techniques are needed to reach the accuracy of MASt3R-SLAM.

\begin{table}[t]
  \centering
  \footnotesize
  \setlength{\tabcolsep}{5pt}
  \caption{Training of the \egonet for each dataset, and the error of its position for a hidden anchor frame relative to interpolating between the neighboring anchor frames, on videos that the network did not see in training.}
\label{tab:egonet}
  \begin{tabular}{@{}lrrrr@{}}
    \toprule
              & \multicolumn{2}{c}{Training video} & Training   & Error vs. \\
    \cmidrule(lr){2-3}
    Dataset   & Clips & Hours                       & (GPU min.) & interpolation \\
    \midrule
    EgoVerse  & 5{,}447 & 7.8 & 136 & $-$52\% \\
    HOT3D     &   933   & 1.3 &  21 & $-$56\% \\
    EgoDex    &   974   & 2.2 &  36 & $-$33\% \\
    Ego-Exo4D &   180   & 2.8 &  52 & $-$48\% \\
    HD-EPIC   &   180   & 3.0 &  55 & $-$54\% \\
    \bottomrule
  \end{tabular}
\end{table}
\begin{table}[t]
  \centering
  \footnotesize
  \setlength{\tabcolsep}{4.5pt}   \caption{The 938 HOT3D test clips encoded with five codecs at the same picture quality (luma PSNR of 41.6--42.1\,dB): label error of \name at SLAM rates of 10\%, 5\% and 2\% and of MASt3R-SLAM (SLAM) on the same files.}
  \label{tab:codecs}
  \begin{tabular}{@{}llrrrr@{}}
    \toprule
                  &         & \multicolumn{4}{c}{Label error (cm)} \\
    \cmidrule(lr){3-6}
    Codec         & Encoder & 10\% & 5\% & 2\% & SLAM \\
    \midrule
    H.264         & libx264 & 0.89 & 0.98 & 1.63 & 1.04 \\
    MPEG-4 Part 2 & FFmpeg  & 0.91 & 1.02 & 1.87 & 1.02 \\
    H.265         & libx265 & 0.94 & 1.04 & 1.83 & 1.06 \\
    VP9           & libvpx  & 0.91 & 1.02 & 1.82 & 1.04 \\
    AV1           & SVT-AV1 & 0.92 & 1.00 & 1.68 & 1.03 \\
    \bottomrule
  \end{tabular}
\end{table}

\paragraph{The \egonet adds accuracy at little training cost.}
The network predicts the positions of the frames between two anchor frames, which the motion index does not provide.
We train it with anchor dropout (\S\ref{sec:design:track}): we hide some anchor frames of a video and let the network predict their poses from the remaining ones.
The SLAM poses that \name computes anyway are therefore its only supervision, and it needs no ground truth.
Training takes 21--136 minutes on one A40 GPU per dataset, on 1.3--7.8 hours of its video (\cref{tab:egonet}).
On videos that it did not see in training, its position error is 33\%--56\% lower than that of interpolation.
Interpolation knows only the poses of the two anchor frames, while the network also reads the motion vectors of the frames between them.
In the complete system, it lowers the label error by 5\%--34\% at the default SLAM rate and by 22\%--57\% at 2\% (\cref{fig:ablation}), so the refinement starts from a better initial guess.

\subsection{Sensitivity Study}
\label{sec:eval:encoding}

\name reads the motion vectors of the video file, and these depend on how the video was encoded.
We therefore test \name with other codecs: we encode the 938 test clips of HOT3D, which is released as JPEG frames, with five codecs at the same picture quality (\cref{tab:codecs}); \cref{app:enc} covers further encoder settings.

\paragraph{The accuracy holds across codecs.}
With H.265, VP9, AV1 and MPEG-4 Part 2, the label error of \name at SLAM rates of 10\% and 5\% is at most 6\% above its error with H.264, the codec of our default encoding.
With all five codecs, \name is as accurate as MASt3R-SLAM on the same files at its default SLAM rate, and more accurate at a SLAM rate of 10\%.
This is because all five codecs store block motion vectors that follow the same camera motion, and \name corrects their errors with the SLAM poses of the anchor frames and the refinement (\S\ref{sec:design:track}).
\name thus does not depend on a specific codec.

\section{Discussion and Future Directions}
\label{sec:discussion}

\paragraph{Motions beyond manipulation.}
\name targets egocentric manipulation video, in which the head is nearly still for most of the time and turns fast only for short periods (\S\ref{sec:bg:opportunity}).
\anchoring moves a fixed number of anchor frames to these periods, which is effective only while these periods are short.
During locomotion, e.g., walking, the head moves for most of the time, so keeping the accuracy takes a higher SLAM rate and the saving shrinks.
We do not measure \name on locomotion separately, and extending it to such motion is future work.

\paragraph{Lower SLAM rates.}
\name needs a SLAM rate of about 5\% to match the accuracy of SLAM on every frame: at 2\% its error rises on four of the five datasets (\cref{fig:acccost}).
A method that keeps this accuracy with fewer anchor frames would reduce the GPU cost further, and we leave it to future work.

\paragraph{The whole labeling pipeline.}
\name accelerates one stage of the labeling pipeline: with it, head-pose estimation falls to 28\%--48\% of the labeling time (\S\ref{sec:eval:perf}).
The other stages, such as hand-pose estimation and captioning, now dominate the whole pipeline, and reducing their cost is future work.

\section{Related Work}
\label{sec:related}

\paragraph{Egocentric video labeling.}
Existing pipelines~\cite{nvidia2026gr00t2,zheng2026egoscale,li2025vitra,huang2025vipe} estimate the head pose by running SLAM on every frame~\cite{campos2021orbslam3,teed2021droidslam,li2025megasam,murai2025mast3rslam}.
Recent work reduces the cost of each frame~\cite{lipson2024dpvslam} or drops frames with a learned gate~\cite{xiong2026leangate}, but still runs a network on every frame.
\name is complementary to them, as it chooses the frames SLAM runs on without a~\mbox{network}.

\paragraph{Camera motion from motion vectors.}
Motion vectors have been used to estimate global camera motion~\cite{tan2000rapid,kas2009rough}, and as input for activity recognition~\cite{karaman2014hhmm}, pose regression~\cite{guo2018deeppose} and structure from motion~\cite{turner2022mvsfm}.
The closest systems put codec data inside the tracker itself~\cite{turner2023movslam,hilscher2026voca,he2026ags} and still track every frame.
In contrast, \name leaves SLAM unchanged and uses motion vectors to choose the frames SLAM runs on and to track the head pose between them.
To our knowledge, it is the first egocentric video labeling system that exploits both the motion vectors and the uneven head motion of this workload.

\paragraph{Video analytics systems.}
Video analytics systems also avoid running an expensive model on every frame.
Some filter frames, build a cheap index, or adapt the frame rate and resolution before the model runs~\cite{kang2017noscope,hsieh2018focus,li2020reducto,jiang2018chameleon}.
Others run the model on a few frames and propagate its results to the remaining ones~\cite{chen2015glimpse,agarwal2023boggart,bang2023seiden}, in some cases with the motion vectors of the video codec~\cite{liu2019eaar,hwang2022cova,yeo2022neuroscaler}.
Their outputs are object labels, query answers or enhanced pixels, for which a skipped frame can reuse or shift the result of a nearby frame.
In contrast, \name labels video from a moving camera, where every frame needs its own accurate camera pose.

\paragraph{Data pipelines for ML training.}
Systems for the data side of training speed up the input pipeline that feeds the GPUs: CoorDL~\cite{mohan2021coordl} mitigates data stalls by coordinating data loading and caching across jobs, tf.data~\cite{murray2021tfdata}, Plumber~\cite{kuchnik2022plumber}, Cachew~\cite{graur2022cachew} and Pecan~\cite{graur2024pecan} tune, cache and place preprocessing operators~\cite{chen2026olddog}, SAND~\cite{ye2025sand} reuses decoded video during training, and Ray Data~\cite{luan2025raydata} schedules pipelines that mix CPU and GPU stages.
These systems make existing operators run more efficiently at training time.
\name instead reduces the work of one operator, head-pose labeling, which runs once per video before training, and is complementary to them.

\section{Conclusion}
\label{sec:conclusion}

We presented \name, an egocentric video labeling system that removes most of the GPU work from head-pose estimation, the dominant cost of labeling video for robot foundation models.
It runs SLAM on only a few anchor frames and labels all other frames on the CPU, from the motion vectors already stored in the video file.
\name reduces the GPU hours of head-pose labeling by 7.9--11.8$\times$ at the same accuracy and makes end-to-end labeling 2.6--4.1$\times$ faster.

Smart glasses and smartphones can record far more video than any pipeline can label today.
By cutting the cost of labeling, \name lets far more of this video become training data.
We hope that it helps robot foundation models reach the next~level.

\providecommand{\noopsort}[1]{}

\clearpage
\appendix

\section{CPU Time and One-Time Costs}
\label{app:cost}

\begin{table}[t]
  \centering
  \footnotesize
  \caption{Cost of labeling one hour of video in the timed runs of Section~\ref{sec:eval:perf}. GPU hours: the time of the two GPU stages (SLAM and the depth network) on one four-GPU server, times four. CPU core-hours: the busy time of all CPU cores of the server over all stages of a system, including the CPU work during its GPU stages.}
  \label{tab:cost}
  \begin{tabular}{@{}lrrrr@{}}
    \toprule
              & MASt3R-SLAM & \multicolumn{3}{c}{\name} \\
    \cmidrule(l){3-5}
    Dataset   &           & 10\% & 5\% & 2\% \\
    \midrule
    \multicolumn{5}{@{}l}{\emph{GPU hours per hour of video}} \\
    EgoVerse  & 3.55  & 0.58 & 0.38 & 0.23 \\
    HOT3D     & 3.40  & 0.58 & 0.43 & 0.30 \\
    EgoDex    & 2.52  & 0.34 & 0.21 & 0.13 \\
    Ego-Exo4D & 4.13  & 0.79 & 0.50 & 0.21 \\
    HD-EPIC   & 3.62  & 0.57 & 0.36 & 0.16 \\
    \midrule
    \multicolumn{5}{@{}l}{\emph{CPU core-hours per hour of video}} \\
    EgoVerse  & 9.64  & 2.46 & 1.89 & 1.65 \\
    HOT3D     & 9.03  & 3.77 & 3.32 & 3.52 \\
    EgoDex    & 6.81  & 3.68 & 3.38 & 4.46 \\
    Ego-Exo4D & 10.83 & 4.61 & 3.94 & 3.84 \\
    HD-EPIC   & 9.39  & 4.10 & 3.48 & 3.86 \\
    \bottomrule
  \end{tabular}
\end{table}

\Cref{tab:cost} adds the CPU time to the GPU time of Section~\ref{sec:eval:perf}, for the same timed runs.
A CPU core-hour is one logical core of the server busy for one hour.
We count the busy time of all cores over all stages of a system, including the CPU work during its GPU stages.

\paragraph{GPU time at the three SLAM rates.}
In GPU hours, the gain of \name over MASt3R-SLAM is 5.2--7.3$\times$ at a SLAM rate of 10\%, 7.9--11.8$\times$ at 5\% and 11.5--22.1$\times$ at 2\%.
It is smaller than the reduction in SLAM frames for two reasons.
First, at a SLAM rate of 5\% the GPU time of SLAM shrinks 9.3--13.7$\times$ and not 20$\times$.
SLAM runs on 16.7--19.8$\times$ fewer frames, with the smallest reduction on the datasets with short clips, because every clip also has an anchor at each end.
An anchor frame also takes 1.3--2.2$\times$ the GPU time of an average frame of \fullslam: 15\%--40\% of the anchor frames become keyframes, the frames that SLAM adds to its map, against 2\%--4\% of all frames.
On EgoDex, where the head is almost still, the fewest anchor frames become keyframes (15\%), and the gain is the largest.
Second, the time of the depth network, which runs only on the keyframes that SLAM selects, shrinks 1.3--2.6$\times$.
The gain holds for both kinds of head motion: at a SLAM rate of 5\% it is 8.3$\times$ and 10.1$\times$ on Ego-Exo4D and HD-EPIC, within the range of the three datasets with steadier motion (7.9--11.8$\times$).

\paragraph{\name also needs less CPU time than MASt3R-SLAM.}
At a SLAM rate of 5\%, \name takes 1.9--3.9 CPU core-hours per hour of video, 2.0--5.1$\times$ fewer than the 6.8--10.8 of MASt3R-SLAM.
The reason is that MASt3R-SLAM is not a GPU-only job: it keeps about 11 CPU cores of a four-GPU server busy for as long as it runs.
A lower SLAM rate saves GPU time but not always CPU time: at 2\%, \name takes more CPU time than at 5\% on HOT3D, EgoDex and HD-EPIC, because \tracking takes more CPU time on the longer gaps between anchor frames.

\begin{table}[t]
  \centering
  \footnotesize
  \caption{CPU time of the steps of \name on one core, in CPU-seconds per second of video, at a SLAM rate of 5\%. Each range covers the five datasets.}
  \label{tab:implcost}
  \begin{tabular}{@{}lr@{}}
    \toprule
    Step & CPU-s per video-s \\
    \midrule
    \multicolumn{2}{@{}l}{\emph{\indexing}} \\
    \quad decoding and rotation fit          & 0.16--0.70 \\
    \multicolumn{2}{@{}l}{\emph{\tracking}} \\
    \quad initial guess, with the network    & 0.01 \\
    \quad decoding and optical flow          & 0.13--0.62 \\
    \quad texture maps                       & 0.01--0.07 \\
    \quad bundle adjustment                  & 0.16--1.02 \\
    \quad frames outside all gaps            & 0.01--0.26 \\
    \bottomrule
  \end{tabular}
\end{table}

\paragraph{Cost of the whole pipeline.}
For the whole pipeline on the H200 server of \cref{fig:gpus}, labeling one hour of video holds a GPU for 1.14--1.44 hours with \fullslam and for 0.35--0.50 hours with \name at a SLAM rate of 5\%.
At \$6.87--7.90 per H200 hour of reserved capacity~\cite{aws2026capacityblocks,google2026dwspricing}, labeling one million hours of video costs \$7.8--11.4 million with \fullslam and \$2.4--4.0 million with \name.
The other stages of the pipeline now take about half of its time or more and bound any further gain.

\paragraph{CPU time of each step.}
\Cref{tab:implcost} divides the CPU time of \indexing and \tracking among their steps, at a SLAM rate of 5\%.
It covers these two techniques only, and it is measured with one worker on an idle server, on development clips.

\begin{table}[t]
  \centering
  \footnotesize
  \caption{The two \fullslam baselines without a GPU. CPU only: CPU core-hours per hour of video of their neural networks alone, a lower bound. GPU: GPU hours per hour of video of the timed runs (\S\ref{sec:eval:perf}).}
  \label{tab:cpuonly}
  \begin{tabular}{@{}lrrrr@{}}
    \toprule
              & \multicolumn{2}{c}{MASt3R-SLAM} & \multicolumn{2}{c}{DPV-SLAM} \\
    \cmidrule(lr){2-3} \cmidrule(l){4-5}
    Dataset   & CPU only & GPU & CPU only & GPU \\
    \midrule
    EgoVerse  & $\geq$628 & 3.55 & $\geq$34 & 0.69 \\
    HOT3D     & $\geq$569 & 3.40 & $\geq$31 & 0.70 \\
    EgoDex    & $\geq$434 & 2.52 & $\geq$40 & 0.59 \\
    Ego-Exo4D & $\geq$628 & 4.13 & $\geq$83 & 1.18 \\
    HD-EPIC   & $\geq$580 & 3.62 & $\geq$96 & 1.22 \\
    \bottomrule
  \end{tabular}
\end{table}

\paragraph{MASt3R-SLAM and DPV-SLAM on CPUs.}
Neither baseline runs without a GPU, because parts of both exist only as GPU code.
As a lower bound on their cost on CPUs, we time their neural networks alone on CPU cores, with the same weights, input size and number of calls per frame as in the GPU runs (\cref{tab:cpuonly}).
The networks of MASt3R-SLAM take at least 434--628 CPU core-hours per hour of video, and those of DPV-SLAM at least 31--96.
\name at a SLAM rate of 5\% takes 1.9--3.9 CPU core-hours and 0.21--0.50 GPU hours.
With the depth network on CPU cores as well, one A40 GPU does the work of at least 170--192 CPU cores for MASt3R-SLAM and of 87--102 for DPV-SLAM.
The bound counts only the parts that have a CPU implementation, and we timed them on shared servers while other jobs ran.

\paragraph{Two one-time costs are not part of these timings.}
First, HOT3D is released as JPEG frames, and encoding them as H.264 video takes 253\,s on the CPUs of one server per hour of video.
Both systems read the encoded video.
Second, training the \egonet on 1.3--7.8 hours of video takes 21--136 GPU minutes once per dataset; retraining it for new tasks and participants is optional (\cref{app:setup}).
Not included is the GPU time of the label run that gives the \egonet its training signal: SLAM and the depth network on the anchor frames of the 1.3--7.8 hours of training video, at all three SLAM rates.

\section{Experiment Details}
\label{app:setup}

\paragraph{Test clips and baselines.}
\name labels all 378{,}732 test clips.
Running SLAM on every frame of every test clip would be too expensive and take too long: MASt3R-SLAM alone needs 7.9--11.8$\times$ the GPU time of \name at a SLAM rate of 5\% (\S\ref{sec:eval:perf}).
The two \fullslam baselines therefore label 84{,}033 of the test clips: all clips of HOT3D, and on the other four datasets the clips of an initial test set and a random sample of 10--20\% of the clips added later (11{,}717 clips of EgoVerse, 938 of HOT3D, 69{,}033 of EgoDex, 1{,}731 of Ego-Exo4D and 614 of HD-EPIC).
The ablation of \cref{fig:ablation} uses the 12{,}149 clips of the initial test set (8{,}685 of EgoVerse, 471 of HOT3D, 2{,}136 of EgoDex, 497 of Ego-Exo4D and 360 of HD-EPIC).
Of the EgoVerse test clips, 1{,}017 served as pass/fail checks while \name was built.
A further 8.3 hours of clips were used with ground truth during development; they are not test clips.

\paragraph{Fisheye video.}
HOT3D, Ego-Exo4D and HD-EPIC are fisheye video of 1408$\times$1408 pixels (\cref{tab:datasets}).
SLAM, the depth network and \tracking read a 1024$\times$768 pinhole rendering of it; \indexing reads the original file.

\paragraph{Baseline settings.}
DPV-SLAM runs on every frame of the same 84{,}033 clips as MASt3R-SLAM, with its authors' default settings and its loop closure on, metric scale from the same depth network, and the same scoring.
SLAM + interpolation runs MASt3R-SLAM on evenly spaced frames of the same 84{,}033 clips (1 in 10, 1 in 20 or 1 in 50 frames, always with the first and the last frame of the clip), takes its metric scale from the same depth network, and interpolates the head poses of the other frames; it uses no part of \name.
On a clip where a system, a baseline or \name, gives no usable trajectory, its label error is scored with a static head.
A clip has no usable trajectory if the system gives no trajectory at all, or if in its trajectory the head jumps by more than 0.5\,m or turns by more than 90$^\circ$ between two consecutive frames, or moves by more than 2\,m within one second.

\paragraph{Training of the \egonet.}
The \egonet is trained separately for each dataset on the dataset's own videos; its only training signal is the SLAM poses of the anchor frames, which \name computes anyway, and it never sees ground truth.
The training set is small: 933 clips of HOT3D (1.3 hours), 974 of EgoDex (2.2 hours), 180 of Ego-Exo4D (2.8 hours), 180 of HD-EPIC (3.0 hours) and 5{,}447 of EgoVerse (7.8 hours).
No video is labeled by a network that was trained on it: on EgoVerse the network is trained on development videos only, and on each of the other four datasets we train three networks, each on two thirds of the videos, and label every video with the network that did not see it.
The clips that were added to the test set after these networks were trained are labeled in the same way.
On HOT3D and EgoDex they are labeled by one of the three networks, none of which was trained on them.
On EgoVerse, Ego-Exo4D and HD-EPIC, many of the added clips come from tasks or participants that the first networks never saw; we retrain the networks with videos of these tasks and participants, and label most of these clips with a retrained network that was not trained on their video.
The retrained networks label 10{,}393 test clips (5{,}519 of EgoVerse, 4{,}336 of Ego-Exo4D and 538 of HD-EPIC); their training sets hold 15--69 more hours of video.
Retraining is optional and not necessary for the accuracy of \name: at a SLAM rate of 5\% it lowers the label error of these clips by only 0.02--0.05\,cm, at a cost of up to 32 GPU hours.

\paragraph{Label error.}
Let $R_t$ and $p_t$ be the rotation and the position of the head in frame $t$.
A point $x$ that is given relative to the head in a later frame $s$ lies at $\Delta R\,x + \Delta p$ relative to the head in frame $t$, where $\Delta R = R_t^{\top} R_s$ and $\Delta p = R_t^{\top} (p_s - p_t)$.
The label error of this point is
\begin{equation*}
  \bigl\lVert (\Delta \hat{R} - \Delta R)\,x + (\Delta \hat{p} - \Delta p) \bigr\rVert ,
\end{equation*}
where $\Delta \hat{R}$ and $\Delta \hat{p}$ come from the estimated head poses and $\Delta R$ and $\Delta p$ from the ground truth of the dataset.
It counts errors in the rotation and in the position of the head together, and it is zero when the estimated motion of the head between the two frames equals the true one.
On EgoVerse, $x$ is the ground-truth position of a wrist, and the error is averaged over both hands and over the 30 frames $s = t, \dots, t+29$ of one second; this is the action label that EgoWAM trains on.
On the other four datasets, $x$ is a point 0.5\,m in front of the camera and $s = t + 30$, one second later: Ego-Exo4D and HD-EPIC have no 3D hand positions, and we use the same definition on HOT3D and EgoDex.
A window starts at every third frame of a clip, and a window that reaches the end of the clip stops at its last frame.
We report the mean over all windows of all test clips, with a 95\% confidence interval from 1{,}000 resamplings of the episodes or recordings.

\paragraph{Other measures.}
Besides the mean label error we report the share of windows with an error above 5\,cm, and two standard pose measures over the same one-second windows: the head rotation error, the angle between the estimated and the true rotation of the head over the window, and the head position error, the distance between the estimated and the true movement of the head over the window.

\paragraph{Head-motion statistics.}
\Cref{fig:headspeed} covers 100{,}021 clips of the five datasets and uses the poses recorded by the devices.
The angular speed is measured over windows of 24 past and 48 future frames.
The burstiness of a dataset is that of its median clip, and even motion gives 1$\times$.

\paragraph{Hardware and timed runs.}
Besides the six servers with four NVIDIA A40 GPUs of Section~\ref{sec:eval:setup}, we use three servers with one A40 each; the RTX 4090 (24\,GB) is in a workstation and the H200 (141\,GB) in a cloud server.
The GPU time of Section~\ref{sec:eval:perf} is the time of the two GPU stages, SLAM and the depth network, on one of the four-GPU servers while nothing else runs on it, times four.
On EgoVerse both systems label the same 568 training episodes (16.9 hours); on the other four datasets \name labels the clips of the initial test set (0.65--7.7 hours) and MASt3R-SLAM a two-hour sample of them (on HOT3D, all 0.65 hours).
One HD-EPIC piece, on which MASt3R-SLAM hangs, is left out of its two-hour sample.
The rest of \name runs on the CPUs of the same server and takes 60--305\,s per hour of video, the most on EgoDex at a SLAM rate of 2\%.
DPV-SLAM is timed in the same way on the same samples; its 0.59--1.22 GPU hours per hour of video are 3.0--5.1$\times$ fewer than those of MASt3R-SLAM.
Its time per frame grows with the number of keyframes in its map: it is 0.05--0.06\,s on the three datasets with short clips, which end with about 10 keyframes, and 0.11\,s on the minute-long clips of Ego-Exo4D and HD-EPIC, which end with 61--83.
The measurement repeats: on two other servers of the same model the GPU time of \name on EgoVerse is the same within 2\%, and on samples of the clips added later to EgoVerse, HOT3D and EgoDex, \name at a SLAM rate of 5\% needs 7.5--12.0$\times$ fewer GPU hours than MASt3R-SLAM, against 7.9--11.8$\times$ on these three datasets in Section~\ref{sec:eval:perf}.
On the RTX 4090 and the H200 both systems are timed on a sample of about one hour of each dataset (0.65 hours of HOT3D).
There MASt3R-SLAM takes 1.36--1.87 GPU hours per hour of video on the RTX 4090 and 0.84--1.22 on the H200, against 2.5--4.1 on the A40 server, and the gain of \name at a SLAM rate of 5\% is 8.3--9.1$\times$ on the RTX 4090 and 7.4--10.7$\times$ on the H200; on the two GPUs it is 4.9--6.9$\times$ at 10\% and 9.5--16.0$\times$ at 2\%.
For the whole labeling pipeline, the other stages (hand pose, captioning, admission and packaging) are timed on a server of the same model.

\section{Additional Accuracy Results}
\label{app:acc}

\paragraph{Where the error at a SLAM rate of 2\% arises.}
The error that \name adds at a SLAM rate of 2\% comes from the parts of the video in which the head turns fast, where \name places its anchor frames closest together: on Ego-Exo4D and HD-EPIC, this third of the video accounts for 65--75\% of the increase in error from 5\% to 2\%.
In these parts the anchor frames are 0.4--0.6\,s apart at a SLAM rate of 5\%, but up to 1.7\,s apart at 2\%.

\paragraph{DPV-SLAM.}
The label error of DPV-SLAM is 0.94--2.67\,cm.
It is above that of \name at a SLAM rate of 5\% by 0.59, 0.49 and 0.59\,cm on EgoVerse, EgoDex and Ego-Exo4D, where the confidence intervals do not overlap, and by 0.11 and 0.19\,cm on HOT3D and HD-EPIC, where they overlap.
It is 0.60\,cm above that of MASt3R-SLAM on EgoVerse, 0.41\,cm above on EgoDex and 0.52\,cm above on Ego-Exo4D, and on HOT3D and HD-EPIC the 95\% confidence interval of the difference to MASt3R-SLAM includes zero.
DPV-SLAM also gives no usable trajectory on more clips than MASt3R-SLAM on four of the five datasets.
In short clips its error depends on how much the head moves.
On the HOT3D and EgoDex clips of the initial test set in which the head moves less than 4\,cm/s, its label error is 0.4\,cm above that of MASt3R-SLAM; on the HOT3D clips above 12\,cm/s and the EgoDex clips above 4\,cm/s, the confidence interval of the difference includes zero.
The head moves less than 4\,cm/s in 94\% of the EgoDex clips and more than 7\,cm/s in 66\% of the HOT3D clips, which is why DPV-SLAM comes closest on HOT3D.
EgoVerse does not follow this pattern: there its error is 0.5--1.0\,cm above that of MASt3R-SLAM at every head speed.
On Ego-Exo4D and HD-EPIC its higher error comes from the clips on which its trajectory jumps.

\begin{table*}[t]
  \centering
  \footnotesize
  \setlength{\tabcolsep}{4.5pt}
  \caption{ORB-SLAM3 on 21{,}235 of the test clips with baselines, with the other systems on the same clips. No usable trajectory: share of the clips on which ORB-SLAM3 gives none; such a clip is scored with a static head. GPU hours: the depth network that gives the metric scale.}
  \label{tab:orbslam3}
  \begin{tabular}{@{}lrrrrrrrr@{}}
    \toprule
              &        & \multicolumn{4}{c}{Label error (cm)} & No usable & \multicolumn{2}{c}{ORB-SLAM3, per hour of video} \\
    \cmidrule(lr){3-6} \cmidrule(l){8-9}
    Dataset   & Clips  & ORB-SLAM3 & MASt3R-SLAM & DPV-SLAM & \name, 5\% & trajectory & CPU core-hours & GPU hours \\
    \midrule
    EgoVerse  & 10{,}482 & 3.98 & 0.75 & 1.40 & 0.83 & 65.8\% & 0.54 & 0.03 \\
    HOT3D     & 938      & 1.51 & 1.04 & 1.09 & 0.98 & 0.9\%  & 1.25 & 0.19 \\
    EgoDex    & 8{,}958  & 2.32 & 0.53 & 0.93 & 0.44 & 73.8\% & 0.61 & 0.02 \\
    Ego-Exo4D & 497      & 4.99 & 2.33 & 2.67 & 2.15 & 9.1\%  & 1.18 & 0.05 \\
    HD-EPIC   & 360      & 5.22 & 2.39 & 2.36 & 2.25 & 5.8\%  & 1.27 & 0.05 \\
    \bottomrule
  \end{tabular}
\end{table*}

\paragraph{ORB-SLAM3.}
ORB-SLAM3~\cite{campos2021orbslam3} tracks hand-designed image features and runs on CPUs.
We run its monocular mode with its authors' settings on every frame of 21{,}235 of the test clips with baselines, with the metric scale from the same depth network and the same scoring as MASt3R-SLAM and DPV-SLAM (\cref{tab:orbslam3}).
It is cheap: 0.5--1.3 CPU core-hours and, for the depth network, 0.02--0.19 GPU hours per hour of video.
It is not accurate on these clips: its label error is 1.5--5.2\,cm, 1.5--5.2$\times$ that of \name at a SLAM rate of 5\%.
On the short clips of EgoVerse and EgoDex, it gives no usable trajectory on 66\% and 74\% of the clips, because its start needs more sideways motion of the camera than these clips have.
On the longer clips of Ego-Exo4D and HD-EPIC, it starts but loses tracking.
On the clips on which all four systems give a usable trajectory, its error is still 1.5--5.8$\times$ that of \name at a SLAM rate of 5\%.
Like the other baselines, ORB-SLAM3 runs on each clip separately; on whole recordings it would have more time to start, which we do not measure.

\paragraph{The other accuracy measures.}
The share of windows with an error above 5\,cm behaves like the mean error: at a SLAM rate of 5\% it is 0.6--10.3\% for \name and 1.0--9.0\% for MASt3R-SLAM.
So do the two pose measures: at a SLAM rate of 5\%, the head rotation error of \name is 0.36--1.14$^\circ$ across the five datasets, against 0.39--1.23$^\circ$ for MASt3R-SLAM on the clips that it labels, and its head position error is 0.49--2.55\,cm against 0.63--2.35\,cm.
On the clips that both systems label, the rotation error of \name is 0.11$^\circ$ above that of MASt3R-SLAM on EgoVerse and 0.03--0.11$^\circ$ below it on the other four datasets.
Its position error is 0.08 and 0.14\,cm below that of MASt3R-SLAM on HOT3D and EgoDex; on EgoVerse, Ego-Exo4D and HD-EPIC it is 0.02, 0.02 and 0.12\,cm above, and the 95\% confidence interval of the difference includes zero.

\paragraph{Label error by head speed.}
We ask whether \name loses accuracy against MASt3R-SLAM when the head moves faster.
\Cref{tab:headspeedacc} groups test clips by the mean translation speed of the head, taken from the poses of the device, and gives the label error of \name at a SLAM rate of 5\% minus that of MASt3R-SLAM in each group.
\name is clearly less accurate only on the fastest clips of EgoVerse, above 12\,cm/s, by 0.28\,cm.
In every other group the difference is at most 0.07\,cm above zero, and on HOT3D, EgoDex and Ego-Exo4D \name has the lower error in several groups.
On Ego-Exo4D and HD-EPIC, the confidence interval of the fastest group includes zero.

\begin{table*}[t]
  \centering
  \footnotesize
  \setlength{\tabcolsep}{6pt}
  \caption{Label error of \name at a SLAM rate of 5\% minus that of MASt3R-SLAM (cm) on the same windows, for test clips grouped by head speed; the number of clips is in parentheses. The table covers only the clips of the initial test set, not those added later, and only the windows that DPV-SLAM also scores: 471 clips of HOT3D, 2{,}136 of EgoDex, 497 of Ego-Exo4D, 360 of HD-EPIC, and 7{,}919 of the 8{,}685 of EgoVerse, those whose device poses give a head speed. An asterisk marks a difference whose 95\% confidence interval excludes zero. Groups with fewer than 20 clips are left out.}
  \label{tab:headspeedacc}
  \begin{tabular}{@{}llllll@{}}
    \toprule
              & \multicolumn{5}{c}{Mean translation speed of the head (cm/s)} \\
    \cmidrule(l){2-6}
    Dataset   & under 2 & 2--4 & 4--7 & 7--12 & over 12 \\
    \midrule
    EgoVerse  & $+$0.03$^\ast$ (41) & $-$0.01 (373) & 0.00 (2{,}287) & $+$0.07$^\ast$ (3{,}527) & $+$0.28$^\ast$ (1{,}691) \\
    HOT3D     & \multicolumn{1}{c}{--} & 0.00 (60) & $-$0.07$^\ast$ (93) & $-$0.07$^\ast$ (149) & $-$0.11 (160) \\
    EgoDex    & $-$0.02$^\ast$ (1{,}549) & $-$0.08$^\ast$ (460) & $-$0.48$^\ast$ (106) & \multicolumn{1}{c}{--} & \multicolumn{1}{c}{--} \\
    Ego-Exo4D & \multicolumn{1}{c}{--} & $-$0.16$^\ast$ (47) & $-$0.05 (86) & $-$0.10 (96) & $-$0.26 (265) \\
    HD-EPIC   & \multicolumn{1}{c}{--} & \multicolumn{1}{c}{--} & $-$0.01 (59) & $-$0.03 (87) & $-$0.22 (209) \\
    \bottomrule
  \end{tabular}
\end{table*}

\section{Model Training Details}
\label{app:train}

This section gives the results of Section~\ref{sec:eval:train} for each seed (\cref{fig:train}).

\paragraph{Training.}
Both models are trained with the code and the configuration of the EgoWAM release~\cite{li2026egowam}: the world action model with a 3D-flow target, and its behavior-cloning variant, which shares the trunk and the flow-matching action head and has no world target.
Each run trains on the 568 human training episodes together with the robot episodes of the same task, for 2{,}000 epochs of 100 steps, with 32 human and 32 robot samples per step divided among four A40s.
Runs with the same seed differ only in the head-pose labels of the human episodes and in what is derived from them.
We score the checkpoints of epochs 1{,}200, 1{,}400, 1{,}600, 1{,}800 and 2{,}000 on the held-out episodes and report the mean of the five errors.

\paragraph{Held-out episodes.}
Of the 141 held-out episodes of the fold-clothes task, 18 are copies of training recordings and are left out; the behavior-cloning policy is scored on the other 123, and EgoWAM on the 119 of them that have 3D-flow labels.

\paragraph{EgoWAM trained on labels from \name matches EgoWAM trained on ground truth.}
With ground-truth labels, the action error of EgoWAM is 6.87\,cm and its 3D-flow error is 7.65\,cm, as the mean over three seeds.
The test is sensitive to label quality: a model trained with no head motion is 1.11\,cm worse in action error and 8.25\,cm worse in 3D flow than the mean of the three models trained on ground-truth labels, while two more seeds on ground-truth labels differ from the first by at most 0.26\,cm.
A model trained on MASt3R-SLAM labels is within this seed-to-seed difference of ground truth with both seeds.
So is a model trained on labels from \name at a SLAM rate of 5\% with the first and the third seed: its action error differs from ground truth by $+$0.00 and $-$0.02\,cm and its 3D-flow error by $-$0.05 and $-$0.01\,cm.
With the second seed, its errors are 0.12\,cm and 0.34\,cm below those of the model trained on ground truth.
Models trained on labels from \name at SLAM rates of 10\% and 2\%, with two seeds each, differ from ground truth by $-$0.06 to $+$0.04\,cm in action error and by $-$0.12 to $+$0.09\,cm in 3D-flow error, also within the difference between seeds.
Averaged over the seeds (three at a SLAM rate of 5\%, two each at 10\% and 2\%) and compared with the three ground-truth models, the action error with labels from \name differs by $-$0.03 to $+$0.05\,cm at the three rates, and every 95\% confidence interval includes zero.
The 3D-flow error is within 0.03\,cm of that with ground-truth labels at SLAM rates of 10\% and 5\% ($+$0.03 and $+$0.01\,cm, both 95\% confidence intervals include zero); at 2\% it is 0.21\,cm above ($+$0.12 to $+$0.31\,cm), against $+$0.13\,cm ($+$0.06 to $+$0.20\,cm) for MASt3R-SLAM.
So at a SLAM rate of 2\%, where the mean error of the training labels on the fold-clothes test clips is 1.10\,cm, the cost in the accuracy of EgoWAM is at most 0.21\,cm, small against the 8.25\,cm of a model trained with no head motion.
Compared with models trained on MASt3R-SLAM labels (two seeds), models trained on labels from \name are at most 0.1\,cm worse at all three rates: the action error differs by $+$0.01 to $+$0.09\,cm and the 3D-flow error by $-$0.12 to $+$0.08\,cm.
At SLAM rates of 10\% and 5\% the 3D-flow error is lower than with MASt3R-SLAM labels (95\% confidence intervals $-$0.18 to $-$0.03\,cm and $-$0.19 to $-$0.05\,cm); the only difference above zero is the action error at 2\%, by 0.09\,cm ($+$0.02 to $+$0.18\,cm).

\paragraph{The behavior-cloning policy gives the same result at SLAM rates of 10\% and 5\%.}
With ground-truth labels the action error of the policy is 8.57\,cm, and a second seed differs by $-$0.04\,cm.
A policy trained with no head motion is 1.21 and 1.41\,cm worse with the two seeds.
With labels from \name at a SLAM rate of 5\%, the action error is 8.54 and 8.75\,cm with the two seeds, 0.03\,cm below and 0.18\,cm above that with ground-truth labels (95\% confidence intervals $-$0.21 to $+$0.17 and $+$0.01 to $+$0.36\,cm).
With labels from MASt3R-SLAM it is 0.05 and 0.21\,cm above with the two seeds.
With each seed, the policy trained on labels from \name at a SLAM rate of 5\% is as accurate as the one trained on MASt3R-SLAM labels: the differences are $-$0.08\,cm ($-$0.23 to $+$0.07\,cm) and $-$0.03\,cm ($-$0.18 to $+$0.13\,cm).
With labels from \name at a SLAM rate of 10\%, the action error is 8.41 and 8.57\,cm with the two seeds, 0.16\,cm below that with ground-truth labels with the first seed ($-$0.31 to $-$0.003\,cm) and equal to it with the second ($+$0.00\,cm, $-$0.17 to $+$0.19\,cm), and 0.21\,cm below that with MASt3R-SLAM labels with each seed ($-$0.36 to $-$0.07 and $-$0.40 to $-$0.02\,cm).
At a SLAM rate of 2\% it is 8.49 and 8.88\,cm, 0.08\,cm below and 0.32\,cm above that with ground-truth labels ($-$0.25 to $+$0.10 and $+$0.11 to $+$0.54\,cm).
Compared with MASt3R-SLAM labels, the policy at a SLAM rate of 2\% is 0.13\,cm below with the first seed and 0.11\,cm above with the second ($-$0.28 to $+$0.02 and $-$0.10 to $+$0.31\,cm): the two seeds disagree, and both confidence intervals include zero.
With the second seed, the policy at a SLAM rate of 2\% is also 0.31\,cm worse than the policy at 10\% ($+$0.16 to $+$0.47\,cm); with the first seed the difference is 0.08\,cm ($-$0.05 to $+$0.21\,cm).

\paragraph{DPV-SLAM labels and labels from SLAM + interpolation.}
With DPV-SLAM labels (two seeds), the action error of EgoWAM is 0.27\,cm and its 3D-flow error 0.29\,cm above the errors with MASt3R-SLAM labels (95\% confidence intervals $+$0.18 to $+$0.36 and $+$0.21 to $+$0.37\,cm), 4\% of each error.
The action error of the behavior-cloning policy is 0.06 and 0.07\,cm above the error with MASt3R-SLAM labels with the two seeds, and both confidence intervals include zero.
With labels from SLAM + interpolation on 1 in 20 evenly spaced frames (two seeds), the action error of EgoWAM is 0.48\,cm (7\%) and its 3D-flow error 2.39\,cm (31\%) above the errors with MASt3R-SLAM labels ($+$0.34 to $+$0.65 and $+$2.10 to $+$2.74\,cm); the 3D-flow error is 25\% above with the first seed and 37\% above with the second.
The action error of the behavior-cloning policy is 0.57 and 0.75\,cm above the error with MASt3R-SLAM labels with the two seeds (7\% and 9\%; $+$0.38 to $+$0.76 and $+$0.46 to $+$1.04\,cm).

\section{Ablation Details}
\label{app:abl}

This section gives the details of Section~\ref{sec:eval:ablation}.
Every configuration of \cref{fig:ablation} includes the check on the trajectory, which acts on 32 of the 36{,}447 combinations of clip and SLAM rate.

\paragraph{\anchoring alone needs the same GPU time but is less accurate.}
With \anchoring alone, SLAM runs on the frames that \name chooses for it, and the head poses between two anchor frames are interpolated.
Its GPU time is that of \name at the same rate, because everything else in \name runs on the CPU.
On the test clips of \cref{fig:acccost}, its label error is 1.2--1.9$\times$ that of \name at a SLAM rate of 10\%, 1.8--3.6$\times$ at 5\% and 2.7--6.6$\times$ at 2\%, because interpolation does not recover the motion of the head between two anchor frames (\S\ref{sec:bg:pipeline}).
On the 12{,}149 clips of \cref{fig:ablation}, these ranges are 1.2--1.8$\times$, 1.8--3.4$\times$ and 2.8--7.7$\times$ (\S\ref{sec:eval:ablation}).
At a SLAM rate of 5\% it is 1.5--3.4$\times$ that of MASt3R-SLAM.
The SLAM + interpolation baseline of Section~\ref{sec:eval:setup} runs SLAM on evenly spaced frames instead and uses no part of \name.
\name at a SLAM rate of 5\% has a lower label error than \anchoring alone at 10\% on all five datasets, with 1.4--1.6$\times$ fewer GPU hours; on HD-EPIC the confidence intervals overlap.
The rest of \name adds 21--270\,s on the CPUs of the server per hour of video, the most on EgoDex.

\paragraph{Each step removes part of the remaining error.}
\Cref{fig:ablation} gives the mean label error over all windows for four configurations of \name, on 12{,}149 of the test clips.
On these clips, the rotations of the motion index remove 57\%--88\% of the error that \anchoring alone leaves above the complete system; with the \egonet, at most 0.26\,cm remains at a SLAM rate of 5\% and at most 0.95\,cm at 2\%.
The rest of this paragraph adds the steps one at a time on the development clips of all five datasets and reports the error that remains above the complete system on the windows that lie inside a span of the video that the anchor frames cover.
Every configuration uses the guard against failed SLAM runs, which acts on 8 clip and rate combinations (1 on EgoVerse, 3 on HD-EPIC, 4 on Ego-Exo4D).
With \anchoring alone, the error grows quickly as the SLAM rate decreases, up to 7.5\,cm at 2\%.
The rotations of the motion index remove 51\%--94\% of this error.
With the \egonet, at most 0.18\,cm remains at a SLAM rate of 5\% and at most 0.66\,cm at 2\%; the bundle adjustment removes this remainder.
This last step carries most of the CPU cost: without it, \name needs 9\%--46\% of the CPU time of the complete system, and the motion index and the \egonet together add at most 46 CPU-seconds per hour of video to \anchoring alone.

\paragraph{The anchor placement lowers the error where even spacing makes SLAM lose track.}
We replace the anchor placement of \name (\S\ref{sec:design:anchor}) with even spacing at the same number of anchor frames and change nothing else, on the test clips of \cref{fig:ablation} for three datasets: 360 clips of HD-EPIC, 497 of Ego-Exo4D and 8{,}685 of EgoVerse (\cref{tab:placement}).
On HD-EPIC and Ego-Exo4D, where the head motion is burstiest (\cref{fig:headspeed}b), the label error with the placement is 17\%--40\% lower at every SLAM rate, and each 95\% confidence interval of the difference lies above zero.
At SLAM rates of 10\% and 5\%, SLAM loses track 3.0--5.2$\times$ less often with the placement; at 2\% it loses track 10\%--16\% less often, and the error is still 17\% lower.
On EgoVerse, where the head moves slowly, the error is 7\% and 4\% lower at SLAM rates of 10\% and 5\%, and the confidence interval of the difference includes zero at 2\%.

\section{Video Encoding Details}
\label{app:enc}

Motion vectors depend on how the video was encoded.
The same scene, encoded with a different bitrate, keyframe interval or encoder, yields different motion vectors, so \indexing and the \egonet receive a different input.
We measure the effect on HOT3D, which is released as JPEG frames: we encode all 938 test clips from the original frames with one setting at a time and run \name on the result.
Every step of \name then depends on the encoding: \indexing reads the motion vectors of the encoded file, and the frames that SLAM, the depth network and \tracking read are rendered from the same file.
With our default encoding, libx264 at its default settings (\cref{tab:datasets}), this repeats the HOT3D result of Section~\ref{sec:eval:acc}: 0.98\,cm at a SLAM rate of 5\%.
GPU and CPU times are measured on one server with a single A40 and given relative to the default encoding.

\paragraph{Encodings like those of recording devices cost 0.04--0.07\,cm at a SLAM rate of 5\%.}
Our default encoding differs from what recording devices write: three quarters of its frames are B-frames, which are predicted from an earlier and a later frame, it has one keyframe per five-second clip, and it uses 6.0\,Mbit/s.
Recording devices use higher bitrates and more frequent keyframes: an iPhone in its H.264 mode records 1080p at about 16\,Mbit/s with one reference frame~\cite{apple2026heif,gpac908iphone}, and the Android recorder writes one keyframe per second, at 12\,Mbit/s for 1080p in a recording profile of Google's Pixel phones~\cite{aosp2026stagefright,aosp2026zuma}.
We therefore encode HOT3D with the parameters of an iPhone (16\,Mbit/s, a keyframe every second) and of an Android phone (12\,Mbit/s, a keyframe every second) and with a high-bitrate setting (30\,Mbit/s, a keyframe every 0.5\,s), all with one reference frame and without B-frames, and once with a hardware encoder, the H.264 encoder of the A40, at the iPhone parameters.
At a SLAM rate of 5\% the label error of \name is 1.02--1.05\,cm with these four encodings, against 0.98\,cm with the default encoding; on the same clips the difference is $+$0.04 to $+$0.07\,cm, and each 95\% confidence interval lies above zero.
At a SLAM rate of 10\% the difference is at most 0.05\,cm (0.90--0.95\,cm against 0.90\,cm), and at 2\% it is 0.25--0.27\,cm (1.89--1.90\,cm against 1.64\,cm).
The share of windows with an error above 5\,cm changes from 1.7\% to 1.8--1.9\% at a SLAM rate of 5\%, and the GPU and CPU times stay within 1.02$\times$ and 1.07$\times$ of those with the default encoding.
Removing only the B-frames from the default encoding adds 0.06\,cm, about the same: most of the added error comes from leaving out B-frames.

\paragraph{Bitrate, keyframe interval and codec.}
We then change one property of the default encoding at a time, at a SLAM rate of 5\%.
Between 1.9 and 31.6\,Mbit/s the label error stays within 0.06\,cm of the default encoding (0.95--1.03\,cm); it rises to 1.16\,cm at 1.0\,Mbit/s and to 1.62\,cm at 0.6\,Mbit/s.
A keyframe every 0.5, 1 or 2\,s instead of one per clip changes the label error by less than 0.01\,cm, and each 95\% confidence interval of the difference includes zero.
Encoded as MPEG-4 Part 2 with the structure of the EgoDex files (a keyframe every 12 frames, no B-frames, 4.2\,Mbit/s), the label error is 1.13\,cm, 0.15\,cm above the default encoding.
Across all settings the GPU time is 0.96--1.02$\times$ and the CPU time 0.79--1.15$\times$ that with the default encoding.

\begin{table*}[t]
  \centering
  \footnotesize
  \setlength{\tabcolsep}{4.5pt}
  \caption{The five codecs of \cref{tab:codecs}: quality setting of the encoder, bitrate and luma PSNR on the 938 HOT3D test clips, and the label error of \name minus that with H.264 on the same clips, with 95\% confidence intervals. Last column: the H.264 run with only the output of \indexing taken from the other codec.}
  \label{tab:codecdetail}
  \begin{tabular}{@{}llrrlllr@{}}
    \toprule
                  &                   &        &           & \multicolumn{3}{c}{Label error minus H.264 (cm)} & \indexing \\
    \cmidrule(lr){5-7}
    Codec         & Setting           & Mbit/s & PSNR (dB) & 10\% & 5\% & 2\% & only, 5\% \\
    \midrule
    H.264         & crf 23            &  6.0 & 41.7 & \multicolumn{1}{c}{--} & \multicolumn{1}{c}{--} & \multicolumn{1}{c}{--} & \multicolumn{1}{c}{--} \\
    MPEG-4 Part 2 & q 4               & 10.7 & 42.1 & $+$0.02 ($-$0.00, $+$0.04) & $+$0.04 ($+$0.03, $+$0.06) & $+$0.24 ($+$0.16, $+$0.33) & $+$0.07 \\
    H.265         & crf 24            &  2.8 & 41.6 & $+$0.04 ($+$0.01, $+$0.08) & $+$0.06 ($+$0.02, $+$0.09) & $+$0.20 ($+$0.10, $+$0.31) & $+$0.07 \\
    VP9           & crf 35            &  2.9 & 41.7 & $+$0.01 ($-$0.01, $+$0.04) & $+$0.04 ($+$0.02, $+$0.07) & $+$0.19 ($+$0.12, $+$0.27) & $+$0.06 \\
    AV1           & crf 32            &  2.6 & 41.8 & $+$0.03 ($+$0.00, $+$0.06) & $+$0.02 ($-$0.01, $+$0.06) & $+$0.05 ($-$0.04, $+$0.14) & $+$0.05 \\
    \bottomrule
  \end{tabular}
\end{table*}

\paragraph{Codecs.}
Last, we encode the test clips with five codecs: H.264 with libx264, MPEG-4 Part 2 with the encoder of FFmpeg, H.265 with libx265, VP9 with libvpx, and AV1 with SVT-AV1 (\cref{tab:codecdetail}).
Each encoder keeps its default structure with one keyframe per clip, and its quality setting is the one whose luma PSNR on 60 development clips is closest to that of the default H.264 encoding; we fix the five settings before we encode any test clip.
On the test clips the PSNR is 41.6--42.1\,dB with all five codecs, at 2.6--10.7\,Mbit/s.
The H.264 row is a new run of the default encoding: its label error is 0.89, 0.98 and 1.63\,cm at SLAM rates of 10\%, 5\% and 2\%, within 0.01\,cm of the run above.
\name returns a result for all 938 clips with every codec, and only the keyframe of each clip has no motion vectors.
At a SLAM rate of 5\% the label error with the other four codecs is 0.02--0.06\,cm above that with H.264; the 95\% confidence interval of the difference lies above zero for MPEG-4 Part 2, H.265 and VP9 and includes zero for AV1.
At a SLAM rate of 2\% the difference is 0.19--0.24\,cm for these three codecs and 0.05\,cm for AV1.
MASt3R-SLAM, which reads only the decoded frames, has a label error of 1.02--1.06\,cm on the same files, within 0.02\,cm of its error with H.264, and the 95\% confidence interval of each difference includes zero; its GPU time is the same with every codec.
The label error of \name at a SLAM rate of 5\% minus that of MASt3R-SLAM on the same codec is between $-$0.06 and 0.00\,cm, and every interval includes zero; at 10\% \name has the lower error with all five codecs (by 0.11--0.15\,cm), and at 2\% the higher one (by 0.59--0.85\,cm).
To locate the difference, we repeat the H.264 run at a SLAM rate of 5\% with only the output of \indexing taken from another codec; the anchor frames, the SLAM and depth results and the decoded frames stay those of the H.264 run.
The label error then rises by 0.05--0.07\,cm, at least as much as in the complete run with that codec, so the difference comes neither from the placement of the anchor frames nor from the decoded frames.
On development clips, the head rotation between neighboring frames that \indexing estimates has a median error of 0.07$^\circ$ with each of the five codecs.
We therefore attribute the difference to the input of the \egonet, which is trained on the default H.264 encoding and is not retrained for the other codecs.
This input differs in structure: \indexing links 149--287 pairs of frames per clip with 704--4{,}075 motion vectors per pair, against 259 pairs and 3{,}734 vectors for H.264, and neither number alone orders the five codecs by label error.
For H.265 we also store the rendered frames that SLAM, the depth network and \tracking read as H.265 instead of H.264; the label error changes by less than 0.01\,cm at every SLAM rate.
The GPU time is 1.00--1.10$\times$ and the CPU time of the complete run 0.77--0.91$\times$ that with H.264; these runs were spread over three servers.
Reading the motion vectors alone takes 0.28 CPU-seconds per second of video for H.264, and 0.44$\times$, 1.06$\times$, 0.84$\times$ and 0.67$\times$ as much for MPEG-4 Part 2, H.265, VP9 and AV1; we measure this on one core, with the five codecs interleaved clip by clip.

\paragraph{Other codecs.}
A video in a codec that \name does not read can be converted to H.264 first.
On HOT3D at a SLAM rate of 5\%, this raises the label error by about 0.02\,cm and takes 4.4--5.0 more CPU core-hours per hour of video.

\section{Design Details}
\label{app:design}

This section gives the details of the design of \name that Section~\ref{sec:design} omits.

\subsection{\indexing}
\label{app:design:mv}

\paragraph{Motion vectors in the file.}
A motion vector belongs to a block of a frame, typically 4 to 16 pixels wide, and points to the region of a reference frame that the encoder chose to predict the block from (\S\ref{sec:bg:opportunity}).
Encoders store the frames in an order that differs from the display order, and they store some frames without any reference (intra-coded frames).
For each block, the decoder reports its position, its size, its vector, and the direction of its reference in display order, but not the reference frame itself; \name assigns each vector to the nearest decoded frame in that direction, which is the previous reference frame for a P-frame and the closest reference frame on each side for a B-frame.
In our H.264 videos, the stream headers let most P-frames choose among 2 (EgoVerse), 4 (HOT3D, HD-EPIC) or 5--6 (Ego-Exo4D) reference frames, so a vector can point further back than the nearest one; \name then assigns it to the wrong frame, and the fit treats it like any other vector that disagrees with the head rotation.
The EgoDex videos (MPEG-4 Part 2) contain no B-frames, and each P-frame has a single reference frame, so there every vector is assigned to its true reference.

\paragraph{Details of the fit.}
We call a pair of a frame $i$ and one of its reference frames $j$ an \emph{edge}.
Let $\pi$ be the camera model, which maps a point in the camera frame to a pixel, so that $\pi^{-1}$ maps a pixel to its viewing ray, a unit vector.
For a motion vector $m$ of the edge, with block center $u_m$ and displacement $v_m$, the two viewing rays are $x_m = \pi^{-1}(u_m)$ and $y_m = \pi^{-1}(u_m + v_m)$.
\indexing estimates the rotation of the edge as
\begin{equation}
  \hat{R}_{ij} = \arg\min_{R \in SO(3)} \sum_{m \in E_{ij}} w_m \, \angle\!\left(x_m,\, R\, y_m\right),
  \label{eq:rot}
\end{equation}
where $E_{ij}$ is the set of motion vectors of the edge, $w_m$ is the area of the block, and $\angle(\cdot,\cdot)$ is the angle between two rays.
The sum is over absolute angles and not over their squares, which bounds the influence of the vectors that disagree with the head rotation, and the weight $w_m$ makes every pixel count equally, because encoders use large blocks where the image is uniform and small blocks where it has detail.
Each round of the iteratively reweighted least squares that minimizes \cref{eq:rot} solves the weighted least-squares problem in closed form with the Kabsch algorithm~\cite{kabsch1976solution}, which requires one $3\times3$ singular value decomposition, and then divides the weight of each vector by its angular residual, bounded below by $0.03^\circ$.
The vectors whose influence the absolute angles bound are those on moving objects, those on nearby surfaces with large parallax, and those that the encoder chose for their bit cost.
Zero vectors are left out, because an encoder also assigns them to blocks without texture, where they say nothing about the motion of the camera, and an edge with fewer than 20 remaining vectors is discarded.
When the pipeline has already detected the hands, their bounding boxes are masked as well; in our evaluation only one dataset, EgoDex, uses this option.
The boxes are those that the hand-pose stage of the pipeline has already computed (\S\ref{sec:bg:data}), so this costs no additional GPU time in a complete pipeline.

\paragraph{By-products of the fit.}
Besides the rotation, the fit yields two by-products that the \egonet uses as input (\cref{app:design:net}): the quality of the fit, that is, the number of vectors, the share that agree with the rotation and their mean residual, and a coarse estimate of the \emph{direction} of the translation.
Given the rotation, every vector constrains the translation direction $d$ to a plane, $\left((\hat{R}_{ij}\, y_m) \times x_m\right) \cdot d = 0$, and the direction that satisfies these constraints best follows from a $3\times3$ eigenvalue problem.
The length of the translation cannot be observed from two frames, and the direction is unreliable when the head barely moves, which is why \name treats it as a hint and not as a measurement.

\paragraph{From edges to frames.}
We write the orientation of the camera in frame $t$ as a rotation matrix $R_t$, so that $R_t = R_{t-1}\,\mathrm{Exp}(\delta_t)$, where $\mathrm{Exp}$ maps a rotation vector to its rotation matrix and $\mathrm{Log}$ is its inverse.
For an edge, let $i < j$ be the earlier and the later of its two frames, and let $r_{ij}$ be the rotation vector of its $\hat{R}_{ij}$, oriented forward in time.
Small rotations add to first order, so \indexing solves for the rotation vectors $\delta_t$ of all frames of the video together:
\begin{equation}
  \min_{\{\delta_t\}} \sum_{(i,j)} \frac{1}{(j-i)^2} \Bigl\lVert \sum_{t=i+1}^{j} \delta_t - r_{ij} \Bigr\rVert^2 + \lambda \sum_{t} \lVert \delta_{t+1} - \delta_t \rVert^2 ,
  \label{eq:index}
\end{equation}
where the first sum runs over the edges.
The first term asks the per-frame rotations to agree with every fit, with less weight for fits that span more frames, and the second term gives a frame without motion vectors the rotation of its neighbors.
\Cref{eq:index} is a linear least-squares problem, which \indexing solves once per video.
The weight of its second term is $\lambda = 10^{-2}$.

\paragraph{Missing motion vectors.}
A frame without usable motion vectors, such as an intra-coded frame or a frame in which fewer than 20 vectors remain, has no edge in \cref{eq:index}, and its rotation is filled in from its neighbors by the smoothness term.
\tracking then corrects it like any other error of the initial guess.
Frequent intra-coded frames have no measurable effect on the label error (\cref{app:enc}).

\subsection{\anchoring}
\label{app:design:anchor}

\paragraph{Placement by head speed.}
\anchoring places the anchor frames at equal steps of the accumulated cost of \cref{eq:cost}, with $\alpha = 0.5$.
For a video of $T$ frames and a SLAM rate of $r$, the anchor frames are $N = 1/r$ frames apart on average: the first frame is the anchor frame $a_0$, and with $K = \lfloor T/N \rceil$ gaps the other anchor frames are
\begin{equation}
  a_k = \min \Bigl\{\, t : Q_t \ge \frac{k}{K}\, Q_T \Bigr\},
  \qquad Q_t = \sum_{s=1}^{t} q_s ,
  \label{eq:anchors}
\end{equation}
for $k = 1, \dots, K$.
The first and the last frame of a video are always anchor frames, and a video shorter than $N$ frames receives these two.
The number of anchor frames is at most $K + 1$ for every $\alpha$.

\begin{proposition}[Bounded gaps]
\label{prop:gaps}
Let $0 < \alpha < 1$ and $\bar{N} = T/K$, which equals $N$ up to rounding.
Strictly between two consecutive anchor frames, (i) there are fewer than $\bar{N}/(1-\alpha)$ frames, and (ii) the rotations $\lVert \delta_t \rVert$ of these frames sum to less than $\bar{N}\bar{\delta}/\alpha$.
\end{proposition}

\begin{proof}
The mean of $q_t$ over the video is 1, so $Q_T = T$, and each step of \cref{eq:anchors} is $Q_T/K = \bar{N}$.
By the minimum in \cref{eq:anchors}, $Q_{a_k - 1} < k\bar{N}$ and $Q_{a_{k-1}} \ge (k-1)\bar{N}$, so the frames strictly between $a_{k-1}$ and $a_k$ have a total cost below $\bar{N}$.
Each of them costs at least $1-\alpha$, which gives (i), and at least $\alpha \lVert \delta_t \rVert / \bar{\delta}$, which gives (ii).
\end{proof}

With $\alpha = 0.5$, fewer than $2\bar{N}$ frames therefore lie between two anchor frames, and their rotations sum to less than $2\bar{N}\bar{\delta}$, twice the rotation of an average gap, while a gap in a period of fast rotation is shorter than $N$.

\paragraph{SLAM on sparse frames.}
\anchoring extracts the anchor frames from the video and gives them to MASt3R-SLAM as a sequence.
Consecutive anchors are on average $N$ frames apart, so SLAM sees less overlap between consecutive frames than it does on a full video.
We therefore start a new map after one attempt at relocalization instead of waiting for a frame that SLAM can relocalize: when tracking fails, SLAM tries to relocalize the next anchor frame, and a new map starts at the anchor frame after it, whether or not the attempt succeeded.
The anchors of one map form a \emph{segment} of the video, and \name treats each segment separately.
The code of MASt3R-SLAM is unmodified: we run the authors' release with its default configuration and the known camera calibration, and replace only its demo program by our own, which feeds it the anchor frames and starts the new maps.

\paragraph{Metric scale.}
MoGe-2 runs only on the keyframes that SLAM selects among the anchors.
For each keyframe, \name compares the depth that the network predicts with the depth of the SLAM map at the same pixels and takes the geometric mean of their ratio; the scale of a map is the median over its keyframes.
The scale is estimated per map, because the scales of different maps are unrelated.
A map for which no scale can be estimated takes the median scale of the other maps of the video, and, if there is none, the median of the dataset.

\subsection{\egonet}
\label{app:design:net}

The \egonet corrects the initial guess of \tracking (\S\ref{sec:design:track}).
The patterns that relate the rotation of a head to its translation are hard to write down as rules, and they differ between devices, which are mounted at different positions on the head, so \name learns them.

\paragraph{Formulation.}
The \egonet processes one gap at a time.
Let the gap have anchors $a$ and $b$ and length $L = b - a$, with the anchor poses $(R_a, p_a)$ and $(R_b, p_b)$, where $p_t$ is the position of the camera.
The initial rotations chain the motion index across the gap and distribute the remaining difference to the second anchor pose over its frames:
\begin{equation}
\begin{aligned}
  \bar{R}_{a+k} &= R_a\, \mathrm{Exp}(\delta_{a+1}) \cdots \mathrm{Exp}(\delta_{a+k}), \\
  \tilde{R}_{a+k} &= \bar{R}_{a+k}\, \mathrm{Exp}\Bigl( \tfrac{k}{L}\, \mathrm{Log}\bigl(\bar{R}_b^{\top} R_b\bigr) \Bigr),
\end{aligned}
\label{eq:init:rot}
\end{equation}
for $k = 0, \dots, L$.
The network does not output positions; it outputs how the trajectory deviates from the straight line between the anchors.
For each frame $a+s$ it predicts a velocity deviation $u_s \in \mathbb{R}^3$, and the initial position of frame $a + k$ is
\begin{equation}
  \tilde{p}_{a+k} = p_a + R_a \Bigl( \frac{k}{L}\, d_{ab} + \sum_{s=1}^{k} u_s - \frac{k}{L} \sum_{s=1}^{L} u_s \Bigr),
  \label{eq:init:pos}
\end{equation}
where $d_{ab} = R_a^{\top}(p_b - p_a)$ is the displacement between the two anchors.
The last term of \cref{eq:init:pos} removes the part of the predicted deviation that would not arrive at the second anchor, so the trajectory passes through both anchors exactly, whatever the network predicts.
The network also predicts a small correction to each rotation of the motion index, which is constrained in the same way to vanish at both anchors.
This formulation has three consequences.
The anchors, the most accurate information that \name has, cannot be degraded by the network.
A network that predicts zero reproduces interpolation, so the network only has to learn the difference to it.
And all quantities are expressed in the frame of the first anchor, so the input does not depend on where and in which orientation the recording took place.

\paragraph{Input and architecture.}
For every frame of the gap the network receives 85 numbers: the rotation of the motion index and the quality of its fit, the translation direction estimated from the motion vectors (\cref{app:design:mv}), and, repeated for every frame, the properties of the gap, namely the displacement between its anchors, its length, the metric scale of its map, and the mean velocity of the head in the two neighboring gaps.
The fit quality lets the network judge how far to trust the rotation of each frame, and the neighboring gaps give it the motion of the head before and after the gap.
The network consists of a linear layer, two bidirectional layers of gated recurrent units~\cite{cho2014learning} with 96 hidden units each, and a linear output layer.
It is bidirectional because labeling is offline: the estimate for a frame uses the frames after it as well as those before it.
With 0.28 million parameters it runs on the CPU, and its cost is negligible: together with the scale estimate and the chaining of the rotations it takes about 0.01 CPU-seconds per second of video.

\paragraph{Training without ground truth.}
A network that predicts head motion would normally be trained on ground-truth trajectories or on the output of \fullslam, and both are what \name is meant to avoid.
The anchors themselves are sufficient supervision.
During training we hide some of the anchors of a video, for example every second one, give the network the longer gaps that result, and penalize the distance between its prediction and the hidden anchors, in position and in rotation.
We call this \emph{anchor dropout}.
The training data is thus a by-product of labeling: to train the \egonet for a new dataset, \name runs \indexing and \anchoring on a part of the dataset, trains on the anchors, and continues.
No frame is labeled by anything other than sparse SLAM.
We combine the anchors of all three SLAM rates and several dropout patterns, so that the gaps seen in training cover the lengths that occur at any rate, and a single network serves all rates.
On videos that it did not see in training (each network is trained on two thirds of the training videos of its dataset), the network places a hidden anchor frame closer to SLAM's position for it than a straight line does: at a SLAM rate of 5\% with every second anchor frame hidden, which gives gaps of about 40 frames, its median distance is 0.29--1.49\,cm on the five datasets, 33\%--56\% less than that of the straight line, depending on the dataset.

\paragraph{One network per dataset.}
The patterns that the network learns depend on where the camera sits on the head, on its field of view and frame rate, and on the kind of activity, and a network trained on one dataset transfers less well to another.
\name therefore trains one \egonet for each dataset, once, on a few hours of its video: 1.3--7.8 hours, or 180--5{,}447 clips (\cref{app:setup} gives the size for each dataset).
The training takes 21--136 GPU minutes (\cref{app:cost}), a cost that does not grow with the amount of video labeled afterwards.
We retrain a network only when a dataset gains tasks or participants that the first network never saw (\cref{app:setup}).
For each dataset we train six networks, two variants of anchor dropout with three random seeds each, and average their outputs, which reduces the variance of a single training run.
Each is trained for 35 epochs with AdamW, a learning rate of $10^{-3}$, a weight decay of $10^{-4}$ and a batch size of 256.
A video is never labeled by a network that was trained on its anchors (\S\ref{sec:eval:setup}).
We have not measured how much video a new device needs; the smallest training set in our evaluation is the 1.3 hours of HOT3D.

\paragraph{What remains.}
The \egonet predicts the typical motion, given the rotation and the anchors.
It cannot know the motion that is specific to a moment, such as a lean to the side without a turn of the head, and its error grows with the length of the gap; removing this remainder requires the measurements of the bundle adjustment (\S\ref{sec:eval:ablation}).

\subsection{\tracking}
\label{app:design:track}

\Cref{alg:fill} lists the steps of \tracking on the frames of one map.

\begin{algorithm}[t]
  \caption{\tracking on the frames of one map}
  \label{alg:fill}
  \small
  \begin{algorithmic}[1]
    \Require motion index $\{\delta_t\}$; anchor frames with their anchor poses; the frames of the video
    \Ensure pose $(R_t, p_t)$ of every frame $t$
    \Statex \textit{Motion trajectory estimation}
    \For{each gap between anchor frames $a$ and $b$}
      \State $\tilde{R} \gets$ motion index chained from $R_a$, corrected to reach $R_b$
      \State $\tilde{p} \gets$ straight line, corrected by the \egonet
    \EndFor
    \Statex \textit{Refining the trajectory}
    \State $Z \gets$ point tracks from optical flow
    \State discard the observations in $Z$ that $\tilde{R}$ does not explain
    \State $X \gets$ triangulate the tracks in $Z$ from $(\tilde{R}, \tilde{p})$
    \State $(\hat{R}, \hat{p}) \gets$ minimize (\ref{eq:ba}), starting from $(\tilde{R}, \tilde{p}, X)$
    \For{each gap of length $L$}
      \State $(R, p) \gets$ blend $(\tilde{R}, \tilde{p})$ and $(\hat{R}, \hat{p})$ with weight $\beta(L)$
    \EndFor
    \State \Return $\{(R_t, p_t)\}$
  \end{algorithmic}
\end{algorithm}

\paragraph{Tracks.}
\tracking starts tracks every 8 frames on a regular grid with a spacing of 30 pixels.
Because a track has an observation in every fourth frame only, the smoothness terms of the optimization below carry the deviation measured at every fourth frame to the frames in between.
Three measures keep unreliable tracks out of the optimization.
\emph{Seeding on texture}: optical flow is ambiguous where the image has no texture, so each starting point is moved from its grid position to the most textured location in its immediate neighborhood, where texture is measured by the smaller eigenvalue of the local structure tensor, the criterion of Shi and Tomasi for points that can be tracked~\cite{shi1994good}.
\emph{Weights along the track}: every observation of a track is weighted by the lowest texture that the track has passed through so far, because a track that has crossed a uniform region may have slipped there and remains suspect afterwards.
\emph{A gate on independent motion}: for a static scene point, the image motion that remains after the known rotation of the camera is removed is only its parallax, which is small; an observation that has moved more than $\tau = 30$ pixels beyond what the rotation explains is discarded, which removes most tracks on hands and on moved objects.
Written out, \tracking keeps the observation $z_{nt}$ of point $n$ in frame $t$ only if
\begin{equation}
  \bigl\lVert z_{nt} - \pi\bigl( \tilde{R}_t^{\top} \tilde{R}_{t'}\, \pi^{-1}(z_{nt'}) \bigr) \bigr\rVert \le \tau ,
  \label{eq:gate}
\end{equation}
where $t'$ is the frame in which the track of point $n$ starts and $\tilde{R}_t$ is the rotation of the initial guess.

\paragraph{Objective of the bundle adjustment.}
For each segment, \tracking refines the positions $p_t$ and small rotation corrections $\theta_t$ of the frames between the anchors, together with the 3D positions $X_n$ of the tracked points.
Written out, the complete objective is
\begin{equation}
\begin{aligned}
  & \sum_{(n,t)} w_{nt}\, \rho\!\left( \bigl\lVert \pi\!\left(R_t(\theta_t)^{\top} (X_n - p_t)\right) - z_{nt} \bigr\rVert \right) \\
  & + \frac{1}{\sigma_p^2} \sum_t \lVert e_t \rVert^2
    + \frac{1}{\sigma_a^2} \sum_t \lVert e_{t+1} - 2 e_t + e_{t-1} \rVert^2 \\
  & + \frac{1}{\sigma_\theta^2} \sum_t \lVert \theta_t \rVert^2
    + \frac{1}{\sigma_\omega^2} \sum_t \lVert \theta_{t+1} - \theta_t \rVert^2 ,
\end{aligned}
\label{eq:ba}
\end{equation}
where the first sum runs over the observations, $z_{nt}$ is the observed position of point $n$ in frame $t$, $w_{nt}$ its texture weight, $\rho$ a robust loss, and $e_t = p_t - \tilde{p}_t$ the deviation of the position from the initial guess.
The first term is the reprojection error of standard bundle adjustment.
The second and fourth terms keep the trajectory near the initial guess where the tracks carry little information, and the third penalizes the acceleration of the deviation from it.
The poses of the anchors are constants in \cref{eq:ba}.
The 3D points are initialized by linear triangulation from the initial guess and are eliminated from the linear system of each round, which leaves a system in the free frames only (\S\ref{sec:impl}).
\name does not use the depth maps of the depth network in this optimization.

\paragraph{Combining the initial guess and the measurement.}
The bundle adjustment is more accurate than the initial guess when a gap is long and the scene has texture, and it adds noise of its own when a gap is short and the guess is already close.
\name therefore outputs a weighted combination of the two,
\begin{equation}
  x_t = \tilde{x}_t \oplus \beta(L)\,\bigl(\hat{x}_t \ominus \tilde{x}_t\bigr),
  \label{eq:blend}
\end{equation}
where $\tilde{x}_t$ is the pose of the initial guess, $\hat{x}_t$ that of the bundle adjustment, $\ominus$ and $\oplus$ denote the difference of two poses and its application, and the weight $\beta$ grows with the length $L$ of the gap: for the position it is 0.45, 0.58 and 0.85 at gap lengths of 10, 20 and 50 frames, and for the rotation 0.50, 0.58 and 0.70.
Both estimates coincide at the anchors, so the output remains exact there.
As a safeguard, if the bundle adjustment moves a gap away from the initial guess by more than a fixed distance, its deviation in that gap is scaled back to this distance before the combination.

\paragraph{What each step contributes inside a gap.}
On EgoVerse at a SLAM rate of 5\%, the largest rotation error inside a gap has a median of 2.15$^\circ$ with interpolation between the anchor frames, 0.62$^\circ$ with the rotations of the motion index, 0.45$^\circ$ with the initial guess, and 0.36$^\circ$ after the bundle adjustment; the largest position error has a median of 1.41, 1.41, 0.95 and 0.84\,cm (\cref{fig:gap} shows one such gap).

\subsection{Frames Outside All Gaps and Wrong Anchors}
\label{app:design:failures}

When SLAM loses track on the anchor frames, it starts a new map (\S\ref{sec:design:anchor}).
The frames between two maps, like those before the first anchor frame and after the last, have an anchor pose on one side only.
This is common: at a SLAM rate of 5\%, SLAM starts a new map in up to 38\% of the clips (\cref{tab:slamfail}).

\begin{table}[t]
  \centering
  \footnotesize
  \setlength{\tabcolsep}{4pt}
  \newcommand{\ratecol}[1]{\makebox[2.6em][r]{#1}}
  \caption{How often SLAM loses track on the anchor frames, on our development clips: share of the clips (\%) with at least one new map, and share of the video (\%) outside all gaps.}
  \label{tab:slamfail}
  \begin{tabular}{@{}lrrrrrr@{}}
    \toprule
              & \multicolumn{3}{c}{Clips with a new map} & \multicolumn{3}{c}{Video outside all gaps} \\
    \cmidrule(lr){2-4} \cmidrule(l){5-7}
    Dataset   & \ratecol{10\%} & \ratecol{5\%} & \ratecol{2\%} & \ratecol{10\%} & \ratecol{5\%} & \ratecol{2\%} \\
    \midrule
    EgoVerse  &  6 &  7 &  5 & 3 & 5 & 10 \\
    Ego-Exo4D & 14 & 25 & 44 & 1 & 2 & 11 \\
    HD-EPIC   & 25 & 38 & 81 & 1 & 5 & 22 \\
    \bottomrule
  \end{tabular}
\end{table}

\paragraph{Extrapolation.}
For a stretch of frames of which only one end is known, \name first extrapolates: the rotation comes from the motion index, and the position from a simple model of the body, in which the camera sits at a fixed offset from a pivot point that continues with the velocity it had at the known end, damped over about five frames.
The offset is one vector for all five datasets: we fitted it once on \fullslam trajectories of EgoVerse development clips and scaled it by 1.5, a factor chosen on the same clips; no test clip is used.
Between two maps, it extrapolates from both sides and blends the two results, which joins the maps into a single trajectory.
A video in which SLAM registers no anchor at all receives the extrapolation alone.

\paragraph{Repair.}
When the output violates one of the limits of head motion, \name repairs the anchors as follows.
If two consecutive anchors of one map imply a head speed above 2\,m/s, the map is split between them, so that the anchors after the jump form a map of their own with its own scale; otherwise the smallest map near the violation is discarded and its frames are filled like frames outside all gaps.

\subsection{Settings}
\label{app:design:params}

\name exposes one parameter, the SLAM rate.
Its other settings, listed in \cref{tab:constants}, are constants: we chose them on the development clips and use the same values for all five datasets and all rates, with one exception, the number of bundle-adjustment rounds at a SLAM rate of 2\%.
Besides the camera calibration, two items are specific to a dataset and are obtained once: the \egonet and the median metric scale that serves as the last fallback.

\begin{table}[t]
  \centering
  \footnotesize
  \caption{The fixed settings of \name. The values of $\beta$ are for gaps of 10, 20 and 50 frames.}
  \label{tab:constants}
  \begin{tabular}{@{}lr@{}}
    \toprule
    Setting & Value \\
    \midrule
    \multicolumn{2}{@{}l}{\emph{\indexing}} \\
    \quad reweighting rounds (\cref{eq:rot})            & 6 \\
    \quad lower bound of the residual                   & $0.03^\circ$ \\
    \quad minimum number of vectors per edge            & 20 \\
    \quad smoothness weight $\lambda$ (\cref{eq:index}) & $10^{-2}$ \\
    \multicolumn{2}{@{}l}{\emph{\anchoring}} \\
    \quad placement weight $\alpha$ (\cref{eq:cost})    & 0.5 \\
    \multicolumn{2}{@{}l}{\emph{\egonet}} \\
    \quad hidden units, recurrent layers                & 96, 2 \\
    \quad networks averaged                             & 6 \\
    \multicolumn{2}{@{}l}{\emph{\tracking}} \\
    \quad frame scale for optical flow                  & 1/2 \\
    \quad frame distance of a flow field                & 4 frames \\
    \quad new tracks every                              & 8 frames \\
    \quad grid spacing of the tracks                    & 30 pixels \\
    \quad gate on independent motion                    & 30 pixels \\
    \quad bundle-adjustment rounds                      & 8 (16 at 2\%) \\
    \quad weight $\beta$ (\cref{eq:blend}), position    & 0.45 / 0.58 / 0.85 \\
    \quad weight $\beta$ (\cref{eq:blend}), rotation    & 0.50 / 0.58 / 0.70 \\
    \multicolumn{2}{@{}l}{\emph{Check on the trajectory}} \\
    \quad limits between two frames                     & 0.5\,m, $90^\circ$ \\
    \quad limit within one second                       & 2\,m \\
    \quad repair rounds                                 & at most 4 \\
    \bottomrule
  \end{tabular}
\end{table}

\end{document}